%% file: main.tex
\documentclass[10pt]{article}
\PassOptionsToPackage{table}{xcolor}
\usepackage[accepted]{tmlr}

\input{preamble}

\usepackage{graphicx}
\usepackage{hyperref}
\usepackage{url}

\title{Robuster SAM: Robustifying Segment Anything through Attack-Conditioned Low-Rank Capacity Allocation}

\author{%
  \name Qi Song\textsuperscript{1,2}, Yingjie Lu\textsuperscript{1},
  Ziyuan Luo\textsuperscript{1,2}, Ka Chun Cheung\textsuperscript{2},
  Simon See\textsuperscript{2}, Renjie Wan\textsuperscript{1,*}\\
  \addr \textsuperscript{1} Department of Computer Science, Hong Kong Baptist University\\
  \addr \textsuperscript{2} NVIDIA AI Technology Center, NVIDIA\quad
  \textsuperscript{*} Corresponding author: \texttt{renjiewan@hkbu.edu.hk}%
}

\def\month{11}
\def\year{2026}
\def\openreview{\url{https://openreview.net/forum?id=qzSNQ2wNNh}}

\begin{document}
\raggedbottom

\maketitle

\input{sec/0_abstract}

\input{sec/1_introduction}
\input{sec/2_related_work}
\input{sec/3_method}

\input{sec/4_experiments}

\input{sec/5_conclusion}
\FloatBarrier

\section*{Acknowledgements}
Renjie Group is supported by the National Natural Science Foundation of China under Grant No. 62302415, Guangdong Basic and Applied Basic Research Foundation under Grant No.  2024A1515012822, and the Research Grants Council (RGC) of Hong Kong SAR, China, under a GRF Grant 12203124 and an ECS Grant 22201125.  Ziyuan Luo is supported by a fellowship award from the RGC of Hong Kong SAR, China (Project No. HKBU JRFS2627-2S03).

\bibliography{reference}
\bibliographystyle{tmlr}

\clearpage
\appendix
\input{sec/appendix}

\end{document}

%% file: sec/0_abstract.tex
\begin{abstract}
The Segment Anything Model (SAM) has demonstrated strong zero-shot promptable segmentation, but remains vulnerable to white-box adversarial perturbations. Full-model adversarial training is computationally expensive and may degrade the general representation that makes SAM broadly useful. Low-rank adaptation offers a parameter-efficient alternative, yet conventional LoRA assigns the same rank to every adapted layer and ignores the non-uniform vulnerability of SAM's image encoder. We propose \textbf{Robuster SAM}, a parameter-efficient defense that allocates LoRA capacity according to the adversarial sensitivity of different encoder pathways. Given adversarial examples, we estimate each pathway's contribution to the segmentation loss through the interaction between its activation and loss gradient. Pathways with higher contribution receive larger LoRA ranks, while the remaining pathways use smaller ranks. The original SAM is kept frozen, and only the resulting mixed-rank adapters are optimized through adversarial training. Experiments across three segmentation datasets and multiple adaptive attacks show that Robuster SAM improves white-box robustness while maintaining a favorable trainable-parameter budget. Evaluation on 14 clean zero-shot benchmarks {indicates competitive clean box-prompt segmentation performance}. Comparisons with uniform-rank LoRA and controlled pathway ablations validate that the identified vulnerability hierarchy provides an effective basis for allocating robust adaptation capacity. The code is available on \url{https://github.com/qsong2001/robuter-sam}.
\end{abstract}

%% file: sec/1_introduction.tex
\section{Introduction}
\label{sec:intro}

The Segment Anything Model (SAM)~\citep{kirillov2023segment} has emerged as a prime vision foundation model, revolutionizing a wide spectrum of computer vision tasks~\citep{ma2024segment,chen2023samadapter}. Given its widespread adoption as a core visual backbone, the reliability of its underlying representation is of paramount importance. Yet, small adversarial perturbations can severely corrupt SAM's masks, raising serious safety concerns for downstream applications~\citep{zhang2023attack,han2023sam,liu2025region}. As illustrated in Fig.~\ref{fig:teaser}(a), imperceptible adversarial noise easily distorts SAM's feature space, rendering the model unable to segment target objects and resulting in severely corrupted or fragmented masks.

\input{input/teaser}

Adversarial training (AT)~\citep{madry2018towards} offers a practical defense against adversarial attacks, but applying it directly to a vision foundation model poses two major challenges. \textit{First}, end-to-end adversarial optimization across SAM's massive backbone is computationally prohibitive. \textit{Second}, full-parameter robust fine-tuning risks catastrophic forgetting, compromising the generic representations critical for zero-shot generalization~\citep{kumar2022fine, tsipras2018robustness}. Parameter-efficient fine-tuning (PEFT), particularly LoRA~\citep{hu2021lora}, presents a compelling alternative by confining optimization to a compact trainable subspace while keeping pre-trained weights frozen. However, standard LoRA leaves a fundamental question unanswered: \emph{how should this limited parameter budget be distributed?} Assigning a uniform rank implicitly assumes that all adapted pathways contribute equally to robust adaptation—a flawed assumption given that adversarial perturbations propagate highly non-uniformly through deep vision encoders~\citep{goodfellow2014explaining, xie2019feature}.
{AdaLoRA~\citep{zhang2023adalora} adapts rank budgets using parameter-level importance during fine-tuning, while HyperAT~\citep{lv2026hyperat} generates layer- and defense-conditioned low-rank updates for adversarial training. Building on these allocation and defensive-LoRA directions, we ask whether adversarial feature sensitivity in SAM can determine a fixed capacity allocation before robust fine-tuning. Segmentation-specific attacks such as SegPGD~\citep{gu2022segpgd} further motivate evaluating this allocation against dense-prediction objectives rather than short generic attacks alone.}

This observation shifts the central design question from \emph{``which components should be combined for robust tuning?''} to \emph{``where should a limited trainable budget be placed to most effectively influence the worst-case segmentation objective?''} We cast this problem as \textbf{attack-conditioned capacity allocation}. Specifically, for each candidate pathway in SAM's image encoder, we evaluate the interaction between its activation under an adversarial input and the gradient of the adversarial segmentation loss. This feature--loss interaction captures the first-order influence on the attacker's objective, drawing on gradient-based importance estimation principles~\citep{molchanov2019importance}. {We use this first-order signal to allocate robust adaptation capacity, complementing feature-denoising approaches that learn operators to suppress adversarial feature noise~\citep{xie2019feature}.} Aggregating this signal over a profiling set exposes a hierarchical vulnerability structure within SAM's image encoder, {providing a measurable criterion for selecting the adaptation pathways.}

Guided by this vulnerability structure, we present \textbf{Robuster SAM}. We convert the derived profile into a mixed-rank adapter architecture, allocating higher rank (capacity) to pathways with greater adversarial susceptibility while maintaining lower rank elsewhere. Crucially, this allocation is established prior to robust fine-tuning and remains static. During training, SAM's pre-trained parameters remain frozen, and only the allocated adapters are optimized against adaptive white-box attacks. In this design, adversarial noise serves a \textbf{dual purpose}: first as a \emph{diagnostic probe} to map and structure the trainable subspace, and subsequently as the \emph{inner objective} for robust optimization. Thus, while LoRA provides the parameterization, our key contribution lies in the mechanism that {identifies} \emph{where} parameter capacity is truly required based on the model's {response to the profiling attack}.

Extensive empirical analyses validate both our diagnostic mechanism and its mixed-rank realization. Controlled pathway removal confirms that adapters placed on high-vulnerability pathways contribute significantly more to robust behavior than those on lower-scoring pathways, directly validating our ranking metric. {Additional profiling on SAM-ViT-L/H and SAM2.1 shows recurring early-depth concentration but backbone-dependent high-scoring blocks, supporting backbone-specific capacity diagnosis.} Furthermore, our mixed-rank architecture connects this diagnosis to superior parameter efficiency {in the reported tuning comparison}, {with competitive clean box-prompt zero-shot segmentation across diverse domains}. {Matched-capacity full training on ViT-B/L tests the allocation advantage; residual continuations examine adaptation of robust weights.}

Our key contributions are summarized as follows:
\begin{itemize}
    \item We formulate the parameter-efficient robustification of {SAM} as a budgeted, attack-conditioned capacity allocation problem, {using a frozen-model adversarial feature profile to determine the fixed adapter layout.}
    \item We derive a feature-loss contribution profile from adversarial activations and gradients to instantiate a fixed, mixed-rank adapter architecture, repurposing adversarial attacks for both capacity profiling and robust optimization.
    \item Through controlled pathway ablation, uniform-rank comparisons, adaptive white-box evaluation, and cross-domain transfer, we demonstrate that targeted capacity allocation achieves superior adversarial robustness and parameter efficiency {in the reported tuning recipe} while maintaining clean {box-prompt} zero-shot transfer.
\end{itemize}

%% file: input/teaser.tex
\begin{figure}[t]
    \centering
    \includegraphics[width=1.00\linewidth]{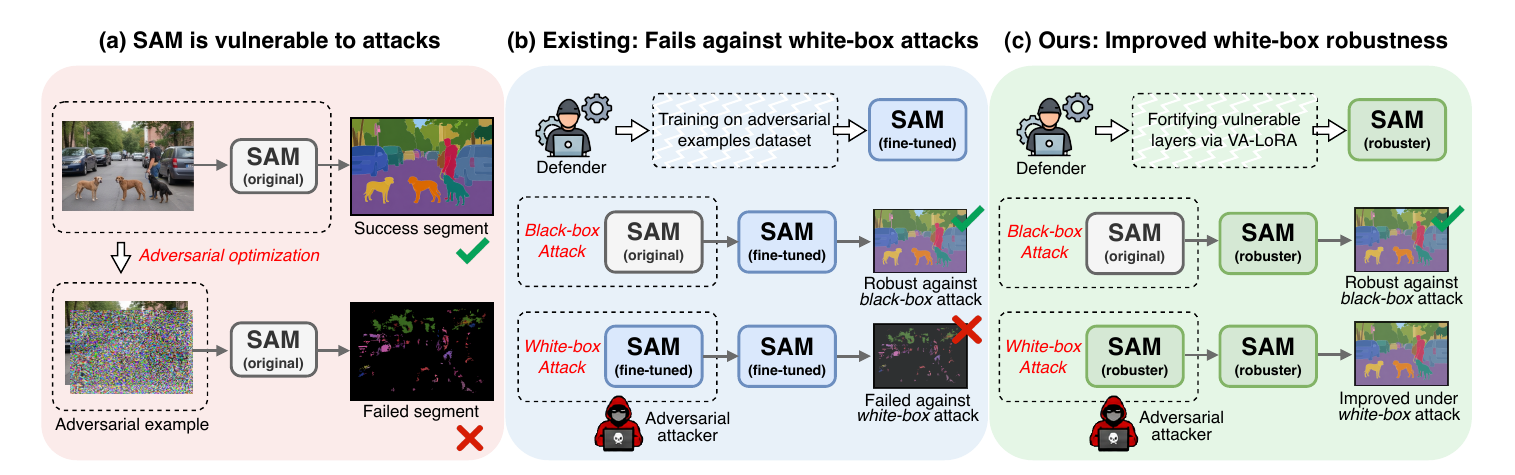}
    \caption{Comparison of adversarial robustness in SAM. \textbf{(a)} The original SAM is highly vulnerable to adversarial attacks, resulting in corrupted masks. \textbf{(b)} Existing methods~\citep{li2024boosting,long2025robust} propose fine-tuning the SAM model on an adversarial examples dataset, {but remain vulnerable in the illustrated white-box examples}. \textbf{(c)} Our proposed \textbf{Robuster SAM} achieves {improved segmentation in these examples} by fortifying vulnerable layers with Vulnerability-Aware LoRA.}
    \label{fig:teaser}
\end{figure}

%% file: sec/2_related_work.tex
\section{Related Work}
\label{sec:related_work}
\subsection{Performance Enhancement of SAM}
Robustness to image degradation and robustness to adversarial inputs pose
different problems. For example, face restoration models must generalize
to unfamiliar degradations~\citep{song2023degradation}, whereas a white-box
adversary can optimize the input against the model being evaluated.

Parallel to the discovery of vulnerabilities, significant efforts have been made to bolster SAM's performance and stability. To improve the precision of segmentation, HQ-SAM~\citep{ke2023segment} introduces a high-quality output token to refine complex boundaries. Regarding environmental stability, RobustSAM~\citep{chen2024robustsam} enhances SAM’s performance on naturally degraded images (e.g., blur, noise, and low-light) through anti-degradation fine-tuning. \tored{GaRA-SAM~\citep{lee2025garasam} selects QKV rank-one components per input for natural corruptions; we instead use adversarial sensitivity to set fixed layer ranks before fine-tuning.} More relevant to our work are the emerging efforts to achieve \textit{adversarial robustness}. Recent studies have attempted to apply adversarial tuning to SAM~\citep{li2024boosting}. Notably, \citet{long2025robust} conducted a comprehensive study on the adversarial robustness of vision foundation models, providing a benchmark for defending SAM against worst-case perturbations. However, these methods often involve high computational costs or uniform adaptation strategies that do not account for the structural heterogeneity of the model. Unlike these works, our proposed \textbf{Robuster SAM} leverages a vulnerability-aware mechanism to achieve efficient white-box robustness, specifically targeting the identified structural weak links within the foundation model.

\subsection{Adversarial Attacks on SAM}
The objective of an attack depends on the output it targets. An attacker
can induce spurious detections~\citep{han2026fabrication}, bias a vision--language
model's image quality score through scene text~\citep{luo2026naturalistic},
or disrupt geometric predictions across views~\citep{song2026mvapg}.
For prompted segmentation, the relevant question is whether the predicted
mask still follows the object when the image changes but the prompt stays fixed.

The vulnerability of deep neural networks to adversarial examples has been a focal point of security research~\citep{szegedy2013intriguing, goodfellow2014explaining}. Recently, this scrutiny has extended to vision foundation models like SAM~\citep{kirillov2023segment}. Attack-SAM~\citep{zhang2023attack} demonstrated that gradient-based white-box attacks can corrupt mask generation. Universal adversarial perturbations can mislead SAM across images~\citep{han2023sam,zhou2024darksam}. Other studies have explored localized vulnerabilities, such as Region-Guided Attacks~\citep{liu2025region}, and the transferability of perturbations across different prompts (Cross-prompt Attack)~\citep{liu2024cross} or even to downstream models~\citep{xia2024transferable}. Black-box settings have also been investigated~\citep{zheng2024black}, proving that an attacker does not require full model access to compromise SAM's reliability. These diverse attack strategies underscore a significant security gap, necessitating the development of dedicated defense mechanisms.

Input perturbations can also serve a protective purpose. Prior work uses
them to impede unauthorized image editing~\citep{song2026blankcanvas}
or 3D reconstruction~\citep{song2024geometrycloak}. Other defenses use
sentinel images to verify dataset use in retrieval-augmented generation~\citep{luo2025imagesentinel}
or preserve embedded messages under attack~\citep{luo2026datawatermark}.
Our objective is to preserve the segmentation mask for a fixed prompt.

\subsection{Adversarial Training and Efficient Adaptation}
Adversarial Training (AT)~\citep{madry2018towards}, typically formulated as a min-max optimization problem using Projected Gradient Descent (PGD), remains the most reliable strategy to defend against white-box attacks. However, standard AT requires continuous forward and backward passes to generate adversarial examples and update all model parameters, making it computationally prohibitive for foundation models like SAM, which contain hundreds of millions of parameters.  To alleviate the heavy training burden of large models, Parameter-Efficient Fine-Tuning (PEFT) techniques, particularly Low-Rank Adaptation (LoRA)~\citep{hu2021lora}, have been widely adopted. LoRA freezes the pre-trained backbone and injects trainable low-rank matrices into the Transformer layers, drastically reducing the number of trainable parameters. Recently, researchers have attempted to combine PEFT with Adversarial Training to achieve efficient robustification~\citep{jia2022vpt, zheng2024efficient,liu2020adversarial}. While these methods reduce {trainable-parameter and optimizer-state storage}, they predominantly apply adaptation modules \textit{uniformly} across all network layers. This uniform allocation implicitly assumes that all feature representations are equally vulnerable to adversarial perturbations. Our work challenges this assumption. By introducing a Vulnerability-Aware LoRA (VA-LoRA), we systematically identify the specific layers that are most susceptible to adversarial gradients and allocate the adaptation budget precisely to these ``weak links.'' This vulnerability-guided approach allows \textbf{Robuster SAM} to achieve {a favorable white-box robustness--parameter trade-off} compared to standard uniform fine-tuning strategies.

{Adaptive allocation and defensive LoRA address complementary aspects of efficient robust tuning. AdaLoRA~\citep{zhang2023adalora} reallocates a singular-component budget using training-time adapter-parameter importance; HyperAT~\citep{lv2026hyperat} generates and merges specialist LoRAs through defense-, layer-, and position-conditioned hypernetworks. Our allocation uses adversarial intermediate-feature sensitivity measured before tuning to select fixed block ranks. The activation--gradient criterion follows Taylor-based importance estimation~\citep{molchanov2019importance}: pruning removes low-importance components, whereas we retain pre-trained pathways and assign adaptation capacity to high-sensitivity ones. Feature denoising~\citep{xie2019feature} learns operators that filter adversarial feature noise; our feature analysis determines where to adapt. SegPGD~\citep{gu2022segpgd} further connects adversarial training to dense-prediction objectives and motivates segmentation-specific evaluation.}

%% file: sec/3_method.tex
\section{Problem Formulation}
\textbf{Segment Anything Model (SAM).} SAM contains an image encoder
$\mathcal{E}$, a prompt encoder $\mathcal{P}$, and a mask decoder
$\mathcal{D}$. Given an image $\boldsymbol{x}$ and a prompt
$\boldsymbol{p}$, the frozen pre-trained model with parameters
$\Theta_0$ predicts
\begin{equation}
    F_{\Theta_0}(\boldsymbol{x},\boldsymbol{p})
    =
    \mathcal{D}\big(
        \mathcal{E}(\boldsymbol{x}),
        \mathcal{P}(\boldsymbol{p})
    \big).
\end{equation}
We denote the ground-truth mask by $\boldsymbol{y}$ and the SAM-style mask
prediction objective by $\mathcal{L}_{\mathrm{seg}}$.
{We use the decoder's single low-resolution mask-logit output
(\texttt{multimask\_output=False}), with equally weighted sigmoid
binary cross-entropy and soft Dice loss, not the predicted mask-quality score.
For sampled logits $z_i$, targets $y_i$, and $s_i=\sigma(z_i)$, this is}
{\begin{equation}
\mathcal{L}_{\mathrm{seg}}
=\operatorname{BCE}(\boldsymbol{z},\boldsymbol{y})
+1-\frac{2\sum_i s_i y_i+1}{\sum_i s_i+\sum_i y_i+1}.
\label{eq:segmentation_loss}
\end{equation}}
{BCE is averaged over sampled locations and both terms over masks.
The implementation samples $112^2$ locations per mask, using threefold
oversampling and a 75\% uncertainty-selected fraction.}

\noindent \textbf{White-Box Adversarial Attack on SAM.} In the white-box
setting, the attacker has access to the model and its gradients. Under an
$L_\infty$ perturbation budget $\epsilon$, it solves
\begin{equation}
    \boldsymbol{\delta}^{\star}
    =
    \arg\max_{\|\boldsymbol{\delta}\|_{\infty}\leq\epsilon}
    \mathcal{L}_{\mathrm{seg}}
    \big(
        F_{\Theta_0}(\boldsymbol{x}+\boldsymbol{\delta},\boldsymbol{p}),
        \boldsymbol{y}
    \big),
    \qquad
    \boldsymbol{x}_{\mathrm{adv}}
    =
    \boldsymbol{x}+\boldsymbol{\delta}^{\star}.
    \label{eq:attack_objective}
\end{equation}
Our goal is to improve robustness to this adaptive attack without updating
the full SAM backbone.

\section{Method}
\label{sec:method}

We propose \textbf{Robuster SAM}, a parameter-efficient framework for
improving the white-box adversarial robustness of SAM. As illustrated in
Fig.~\ref{fig:framework}, the method contains three stages: (i) feature-level
vulnerability profiling, which identifies where adversarial optimization most
strongly influences the segmentation loss; (ii) vulnerability-aware LoRA
allocation, which distributes a fixed adaptation budget according to the
profile; and (iii) adversarial robustification, which optimizes only the
allocated LoRA parameters while keeping the original SAM frozen.

\input{input/framework}

\subsection{Robustness Objective}
\label{subsec:prelim}

Let the candidate adaptation pathways be indexed by
$l\in\{1,\ldots,L\}$, with pathway $l$ assigned LoRA rank $r_l$. We write
$\boldsymbol{r}=(r_1,\ldots,r_L)$ for the complete rank allocation and
$\Theta_{\mathrm{VA}}$ for the corresponding trainable adapter parameters.
If $c_l$ denotes the parameter cost per unit rank for the projections in
pathway $l$, the total trainable cost is
\begin{equation}
    \mathcal{C}(\boldsymbol{r})
    =
    \sum_{l=1}^{L} c_l r_l.
\end{equation}
For a target parameter budget $B$, robust adaptation can be expressed as
\begin{equation}
\begin{aligned}
    \min_{\Theta_{\mathrm{VA}},\,\boldsymbol{r}} \quad 
    \mathbb{E}_{(\boldsymbol{x},\boldsymbol{p},\boldsymbol{y})}
     & [
        \max_{\|\boldsymbol{\delta}\|_{\infty}\leq\epsilon}
         \mathcal{L}_{\mathrm{seg}}
        \big(
            F_{\Theta_0,\Theta_{\mathrm{VA}}}^{\boldsymbol{r}}
            (\boldsymbol{x}+\boldsymbol{\delta},\boldsymbol{p}),
            \boldsymbol{y}
        \big)
    ], \\
    \mathrm{s.t.} \quad 
    & \mathcal{C}(\boldsymbol{r})\leq B,
\end{aligned}
\label{eq:budgeted_robust_objective}
\end{equation}
where $F_{\Theta_0,\Theta_{\mathrm{VA}}}^{\boldsymbol{r}}$ denotes SAM with
the frozen parameters $\Theta_0$ and the allocated adapters. Jointly
searching over discrete rank assignments would require robustly fine-tuning
many candidate models. We instead estimate pathway vulnerability using the
frozen model, determine $\boldsymbol{r}$ before fine-tuning, and then optimize
only $\Theta_{\mathrm{VA}}$.

\subsection{Model Vulnerability Profiling}
\label{subsec:vulnerability_analysis}

Adversarial attacks on SAM do not perturb all internal representations equally. Some layers produce features that contribute more directly to the adversarial loss, and these layers become natural targets for efficient robustification. Let $\boldsymbol{h}_l(\boldsymbol{x}_{adv})$ be the feature of the $l$-th image-encoder block under an adversarial input, and let
\begin{equation}
    \mathcal{L}_{adv}
    =
    \mathcal{L}_\text{seg}
    \big(
    \mathcal{D}(\mathcal{E}(\boldsymbol{x}_{adv}), \mathcal{P}(\boldsymbol{p})),
    \boldsymbol{y}
    \big)
\end{equation}
be the attack objective. Instead of only measuring feature displacement, we directly estimate how much each feature contributes to the adversarial loss. For each layer, we compute a feature-loss contribution map:
\begin{equation}
    \boldsymbol{a}_l
    =
    |
    \boldsymbol{h}_l(\boldsymbol{x}_{adv})
    |
    \odot
    |
    \nabla_{\boldsymbol{h}_l}
    \mathcal{L}_{adv}
    |,
    \label{eq:feature_contrib_map}
\end{equation}
where $\odot$ denotes element-wise multiplication. Intuitively, a feature location contributes strongly when it is both highly activated and has a large gradient with respect to the adversarial objective. We aggregate this map into a scalar vulnerability score:
\begin{equation}
    v_l
    =
    \mathbb{E}_{(\boldsymbol{x}, \boldsymbol{p}, \boldsymbol{y})}
    [
    \frac{1}{N_l}
    \|
    \boldsymbol{a}_l
    \|_1
    ],
    \label{eq:vul_score}
\end{equation}
where $N_l$ normalizes the number of elements in $\boldsymbol{h}_l$.
{This is a first-order sensitivity surrogate: changing a feature
coordinate by a small fraction of its activation changes the loss, to first
order, by that fraction times its activation--gradient product. Taking
absolute values before aggregation measures the magnitude of local
sensitivity without cancellation between coordinates; it does not estimate
the signed effect of deleting an entire block. We therefore test the score
with independently attacked adapter-removal controls in
Section~\ref{subsec:ablation}, rather than treating the score itself as causal
evidence. The expectation is over $\mathcal{D}_{\mathrm{prof}}$, while
adapter optimization uses $\mathcal{D}_{\mathrm{train}}$. The main robust
model uses the original 2023 SAM-ViT-B. Profiles are measured for a specified
checkpoint, data distribution, and attacker; this conditioning is tested
empirically in Section~\ref{subsec:ablation}.}

\subsection{Vulnerability-Aware Low-Rank Adaptation}
\label{subsec:va_lora}

Full adversarial fine-tuning of SAM is computationally expensive and risks degrading the general visual representation learned from large-scale pre-training. We therefore freeze the original SAM parameters and insert trainable LoRA modules into selected linear layers. For a frozen projection matrix
$\boldsymbol{W}_{0,l}\in\mathbb{R}^{d_{\mathrm{out}}\times d_{\mathrm{in}}}$,
LoRA modifies the forward pass as
\begin{equation}
    \boldsymbol{z}
    =
    \boldsymbol{W}_{0,l}\boldsymbol{h}
    +
    \frac{\alpha}{r_l}
    \boldsymbol{B}_l\boldsymbol{A}_l\boldsymbol{h},
    \label{eq:lora}
\end{equation}
where
$\boldsymbol{A}_l\in\mathbb{R}^{r_l\times d_{\mathrm{in}}}$ and
$\boldsymbol{B}_l\in\mathbb{R}^{d_{\mathrm{out}}\times r_l}$ are trainable
low-rank matrices. The frozen branch preserves SAM's original capability,
while the low-rank branch provides a compact space for robust adaptation.

Guided by the vulnerability profile $\{v_l\}_{l=1}^{L}$, we allocate larger ranks to layers with higher feature-loss contribution and smaller ranks to less sensitive layers:
\begin{equation}
    r_l =
    \Phi_B(v_l)
    =
    \begin{cases}
    r_{\mathrm{high}}, & v_l \geq \tau_B,\\
    r_{\mathrm{low}},  & v_l < \tau_B,
    \end{cases}
    \label{eq:rank_alloc}
\end{equation}
where $\tau_B$ is selected from the vulnerability distribution so that the
resulting allocation satisfies $\mathcal{C}(\boldsymbol{r})\leq B$. This
produces a mixed-rank LoRA design that concentrates trainable capacity on
attack-sensitive pathways while respecting the target parameter budget. The
resulting adapter parameters are denoted by $\Theta_{\mathrm{VA}}$, and all
original SAM weights $\Theta_0$ remain frozen.
{The budget is counted over actual linear maps: for an adapted-module
set $\mathcal{M}$ it is
$\sum_{m\in\mathcal{M}}r_m(d_{\mathrm{in},m}+d_{\mathrm{out},m})$,
including decoder adapters. Thus a block's cost is the sum of its projection
costs, not its rank alone. Our reproducible controls adapt fused QKV,
attention-output, and both MLP projections in every encoder block, together
with 44 decoder linear maps excluding the IoU-prediction head. The prompt
encoder remains frozen. Appendix~\ref{sec:rebuttal_protocol} gives their
decoder ranks, $\alpha/r_m$ scaling, and tensor-derived counts.}

\subsection{Adversarial Robustification}
\label{subsec:adv_training}

After inserting vulnerability-aware LoRA modules, we robustify the model with adversarial training. At each training step, PGD is used to generate adversarial samples under the current model. The optimization objective is
\begin{equation}
    \min_{\Theta_{\mathrm{VA}}}
    \mathbb{E}_{(\boldsymbol{x}, \boldsymbol{p}, \boldsymbol{y})}
    [
        \max_{\|\boldsymbol{\delta}\|_\infty \leq \epsilon}
        \mathcal{L}_\text{seg}
        \Big(
            F_{\Theta_0,\Theta_{\mathrm{VA}}}^{\boldsymbol{r}}
            (\boldsymbol{x}+\boldsymbol{\delta},\boldsymbol{p}),
            \boldsymbol{y}
        \Big)
    ].
    \label{eq:minmax}
\end{equation}
The allocation $\boldsymbol{r}$ remains fixed during this stage, and only
$\Theta_{\mathrm{VA}}$ is updated. This design makes adversarial
robustification {efficient in trainable-parameter and optimizer-state storage}, while the frozen SAM
backbone {retains its pre-trained weights as the reference branch}. The
overall procedure is summarized in Algorithm~\ref{alg:robuster_sam}.
{Although only adapter gradients are needed for the outer update,
every inner PGD step differentiates the mask loss through the full encoder
to the input. This separates the trainable-state budget from attack-generation
cost; matched wall-time and memory measurements are reported in
Appendix~\ref{sec:cost_controls}.}

\input{input/algorithm}

%% file: input/framework.tex
\begin{figure}[t]
    \centering
    \includegraphics[width=1.0\linewidth]{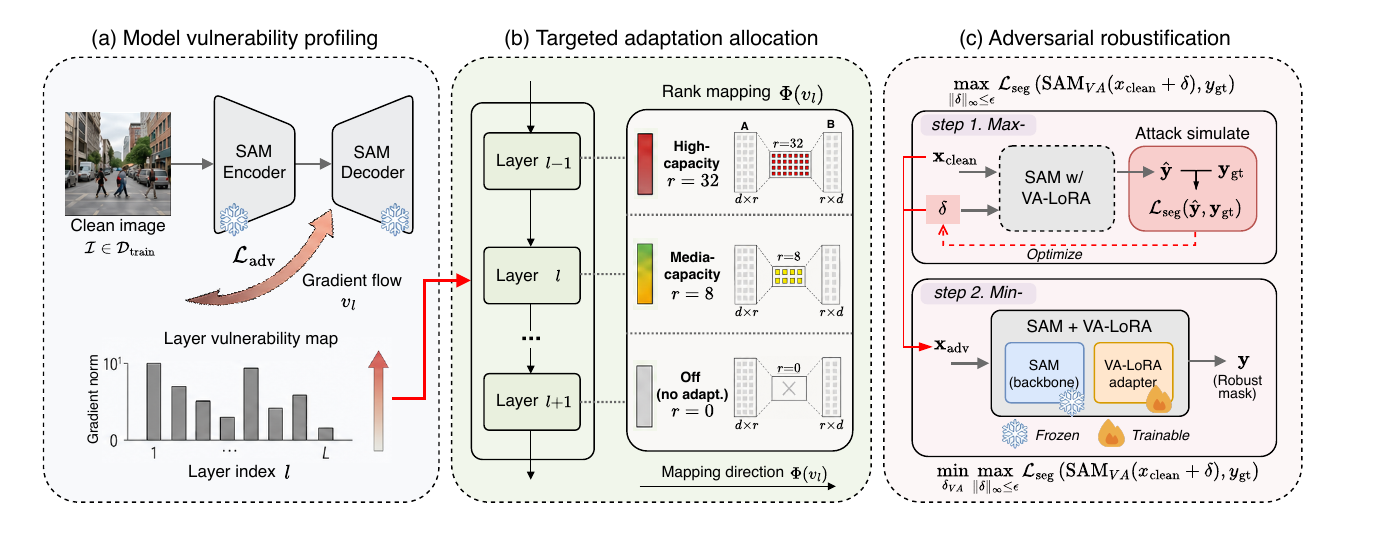}   
    \caption{Overview of the proposed Robuster SAM framework utilizing Vulnerability-Aware LoRA (VA-LoRA) for white-box adversarial robustness. Our method comprises three stages. (a) Model Vulnerability Profiling estimates the feature-loss contribution of intermediate representations under PGD, revealing structural weak links via a vulnerability profile. (b) Targeted Adaptation Allocation uses this profile to assign larger or smaller low-rank adapter capacities to Transformer blocks according to their attack sensitivity. (c) Adversarial Robustification performs min-max training with PGD adversarial examples ($\boldsymbol{x}_{adv}$). The original SAM backbone is frozen to preserve zero-shot performance, and only the strategically placed VA-LoRA adapters are optimized.}
    \label{fig:framework}
\end{figure}

%% file: input/algorithm.tex
\begin{algorithm}[t]
\caption{Attack-Conditioned Capacity Allocation for Robuster SAM}
\label{alg:robuster_sam}
\textbf{Input:} Frozen SAM $\Theta_0$, profiling set
$\mathcal{D}_{\mathrm{prof}}$, training set $\mathcal{D}_{\mathrm{train}}$,
budget $B$, rank tiers $(r_{\mathrm{low}},r_{\mathrm{high}})$, attack budget
$\epsilon$.\\
\textbf{Output:} Mixed-rank adapter parameters $\Theta_{\mathrm{VA}}^{\star}$.
\let\AND\relax
\begin{algorithmic}[1]
    \FOR{each sample $(\boldsymbol{x},\boldsymbol{p},\boldsymbol{y})$ in
    $\mathcal{D}_{\mathrm{prof}}$}
        \STATE Generate $\boldsymbol{x}_{\mathrm{adv}}$ against the frozen SAM
        under Eq.~\ref{eq:attack_objective}.
        \STATE Compute pathway contributions
        $\boldsymbol{a}_l$ using Eq.~\ref{eq:feature_contrib_map}.
    \ENDFOR
    \STATE Aggregate $v_l$ with Eq.~\ref{eq:vul_score} and choose
    $\tau_B$ under the parameter budget.
    \STATE Assign ranks with Eq.~\ref{eq:rank_alloc}; insert the resulting
    mixed-rank adapters and keep $\Theta_0$ frozen.
    \WHILE{not converged}
        \STATE Sample
        $(\boldsymbol{x},\boldsymbol{p},\boldsymbol{y})
        \sim\mathcal{D}_{\mathrm{train}}$.
        \STATE Regenerate a bounded adversarial example against the current
        adapted model.
        \STATE Update only $\Theta_{\mathrm{VA}}$ using the robust objective in
        Eq.~\ref{eq:minmax}.
    \ENDWHILE
\end{algorithmic}
\end{algorithm}

%% file: sec/4_experiments.tex
\section{Experiments}
\label{sec:experiments}

\subsection{Experimental Setup}
\label{subsec:experimental_setup}

\noindent \textbf{Evaluation Overview.}
We evaluate \textbf{Robuster SAM} from four perspectives: white-box robustness, black-box transfer robustness, clean zero-shot segmentation, and parameter efficiency. Unless otherwise specified, all evaluations use box prompts generated from ground-truth masks, following the standard prompt protocol for promptable segmentation. We report mIoU/IoU on VOC2012~\citep{everingham2012pascal}, COCO2017~\citep{lin2014microsoft}, and ADE20K~\citep{zhou2019semantic} for adversarial robustness, and further evaluate clean zero-shot transfer on 14 datasets.

\noindent \textbf{Datasets and Metrics.}
For adversarial evaluation, we use the validation sets of Pascal VOC2012~\citep{everingham2012pascal}, COCO2017~\citep{lin2014microsoft}, and ADE20K~\citep{zhou2019semantic}. For clean zero-shot evaluation, we additionally test on DOORS~\citep{pugliatti2022doors}, LVIS~\citep{gupta2019lvis}, ZeroWaste-f~\citep{bashkirova2022zerowaste}, NDISPark~\citep{ciampi2021domain}, EgoHOS~\citep{zhang2022fine}, Plittersdorf~\citep{haucke2022socrates}, BBBC038V1~\citep{caicedo2019nucleus}, Cityscapes~\citep{cordts2016cityscapes}, HRSOD-TE~\citep{zeng2019towards}, CAMO~\citep{le2019anabranch}, and BIG~\citep{cheng2020cascadepsp}. We use mIoU as the primary metric for dataset-level comparison and IoU for attack-specific robustness tables.

\noindent \textbf{Baselines.}
We compare against four representative SAM-family models: the original SAM~\citep{kirillov2023segment}, ASAM~\citep{li2024boosting}, RobustSAM/a~\citep{chen2024robustsam}, and RobustSAM/b~\citep{long2025robust}. These baselines cover the unmodified foundation model, adversarially adapted SAM variants, and robust SAM checkpoints with different training strategies. For RobustSAM/b~\citep{long2025robust}, we fine-tuned the SAM model with the same LoRA settings on a pre-generated adversarial examples dataset.

\noindent \textbf{Attack Setting.}
We evaluate under multiple white-box attacks, including FGSM~\citep{goodfellow2014explaining}, PGD-3, PGD-5~\citep{madry2018towards}, CW~\citep{carlini2017towards}, MIFGSM~\citep{dong2018boosting}, and {AutoAttack}. All attacks are $L_\infty$ bounded with $\epsilon=8/255$. During robust fine-tuning, we optimize only the LoRA parameters while keeping the original SAM weights frozen.
{AutoAttack denotes the segmentation-oriented variant used in our
evaluation~\citep{croce2020reliable}. Its candidate losses, optimization
settings and selection rule are specified in
Appendix~\ref{sec:archived_attack_details}.}

\noindent \textbf{{Data Separation and Controlled Comparisons.}}
{Training and profiling data are disjoint from evaluation. The six full-training
configurations share evaluation images and boxes and use 2000 SA-1B images, a
fixed update budget and five seeds. Auxiliary diagnostics use 64-image cohorts;
residual allocation uses 1000 SA-1B images (Appendices~\ref{sec:rebuttal_protocol}
and~\ref{sec:ideal_full_training}).}

\subsection{Main Results}
\label{subsec:main_results}

\input{input/exp_table_1}

\noindent \textbf{White-box Robustness.}
Table~\ref{tab:main_results} reports robustness under six white-box attacks spanning single-step, iterative, optimization-based, momentum-based, and {multi-attack} evaluation. The original SAM is highly sensitive to adversarial perturbations and degrades sharply once the attacker directly optimizes against its segmentation objective. Existing robust variants improve certain attack cases but remain inconsistent across datasets and attack types. In contrast, Robuster SAM consistently achieves the strongest performance across the reported settings, including attacks that differ from the PGD trajectories used during training. {Comparisons with original SAM and ASAM support this pattern across attacks; an independently configured official-RobustSAM check uses the matched 50-step protocol (Appendix~\ref{sec:official_baselines}).}


\noindent \textbf{Qualitative Comparison.}
Figure~\ref{fig:exp1} provides qualitative comparisons under different attacks. The original SAM often produces fragmented masks, shifts its prediction toward irrelevant regions, or misses the prompted object after white-box perturbation. Robuster SAM instead preserves cleaner object boundaries and maintains confidence around the intended foreground across attack types.

\noindent \textbf{Robustness across PGD Steps.}
\label{subsec:pgd_steps}
We further analyze how performance changes as the PGD attack becomes stronger. Figure~\ref{fig:pgd-steps-curve} jointly plots IoU and adversarial loss across PGD steps on COCO2017, {illustrating within-run trajectories rather than a protocol-matched comparison with the benchmark tables}. The original SAM degrades rapidly as the number of iterations increases, while Robuster SAM maintains higher IoU and lower adversarial loss in the displayed run.
{The full-training comparisons evaluate longer 50-step PGD, SegPGD
and ClipMSE attacks in Table~\ref{tab:ideal_full_training} and
Table~\ref{tab:full_budget_backbones}. These fixed-protocol endpoints are
distinct from the archived trajectories.}

\input{input/exp_figure_2}

\noindent \textbf{{Segmentation- and SAM-Specific Attacks.}}
{We evaluate dense BCE PGD, binary SegPGD~\citep{gu2022segpgd}
and box-prompt ClipMSE~\citep{zhang2023attack} for 50 updates with fixed
boxes, one seeded random start and the same perturbation budget.
Table~\ref{tab:ideal_full_training} compares the full-training ViT-B
allocations under this common protocol. Mixed ranks improve all three attack
means over uniform, random and reverse static layouts at the same budget.
The paired training-seed intervals are reported in
Table~\ref{tab:ideal_full_training_paired}; the larger-backbone comparison
is in Table~\ref{tab:full_budget_backbones}. These results concern the shared
multi-objective training recipe, not unseen-attack transfer or attack immunity.
Official-baseline loading checks are reported separately in
Appendix~\ref{sec:official_baselines}.}
\tored{Profile-guided mixed also achieves higher mean IoU than AdaLoRA
and the HyperAT adaptation under all three attacks.}
\tored{GaRA-style retains high clean IoU, but its IoU drops under the 50-step attacks, most under ClipMSE-50 (Table~\ref{tab:ideal_full_training}). Profile-guided mixed has higher performance under all three attacks.}

\input{input/exp_table_2}

\noindent \textbf{Zero-Shot Segmentation Performance.}
\label{subsec:clean_zero_shot}
Robustness should not come at the cost of destroying SAM's zero-shot segmentation ability. Table~\ref{tab:exp3} therefore evaluates clean mIoU on 14 datasets using box prompts, covering natural images, urban scenes, salient and camouflaged objects, egocentric data, waste segmentation, and biomedical imagery. {Robuster SAM has higher mean clean scores than the original SAM and ASAM in both dataset groups.}
{The point estimates show competitive clean box-prompt segmentation
across these domains, conditional on a ground-truth box rather than prompt
selection. The gains vary across benchmarks; we interpret small margins as
comparable mask quality rather than established superiority. Paired clean
uncertainty for the supplementary controls is reported separately
(Appendix~\ref{sec:paired_uncertainty}).}


\subsection{Black-Box Transfer Attacks}
\label{subsec:black_box}

\input{input/appendix-black-box-tab}

Table~\ref{tab:bb-attack} reports cross-model transfer results. Each block fixes the source model used to generate adversarial examples, and each row evaluates the transferred samples on a target model without recomputing the perturbation. Robuster SAM consistently retains strong performance across off-diagonal black-box settings, indicating that the learned robust features are not only resistant to its own white-box perturbations but also less sensitive to attacks transferred from other SAM-family models.

Robuster SAM obtains a lower IoU under FGSM than under PGD-3 in several transfer settings. This behavior is consistent with our training protocol, which randomly samples the number of PGD steps from 1 to 5 instead of optimizing for a fixed single-step attack. The resulting adapters are trained against a distribution of iterative adversarial trajectories. PGD-3 is closer to the dominant multi-step training regime, whereas FGSM applies one large linearized update and can exhibit a different transfer pattern. Consequently, FGSM is not necessarily the easier attack in a cross-model transfer setting, despite being a weaker optimizer in the white-box setting.

Figure~\ref{fig:bb-atk-exp1} provides qualitative black-box transfer results. The perturbations are generated on a source model and evaluated on different target models. Robuster SAM produces more stable segmentation overlays and confidence maps under these transferred perturbations.

\subsection{Ablation Study}
\label{subsec:ablation}

\input{input/hierarchical_lora_analysis}

\noindent \textbf{Hierarchical LoRA Analysis.}
Figure~\ref{fig:hierarchical-lora-analysis} connects the proposed mechanism to its effectiveness. The feature--gradient profile in panel (a) shows that adversarial loss contribution is heterogeneous across image-encoder blocks, providing the signal used to form low- and high-rank tiers.
{We separate pathway relevance from the benefit of a particular rank
allocation. For the first question, panel (b) removes adapter groups from a
uniform-$r=8$ control and regenerates the attack against every ablated model;
rank differences therefore cannot define the outcome. Top-group removal
causes a large adversarial IoU decrease with little clean change. A paired
image-bootstrap analysis retains the top-group effect and gives a
middle-minus-deep PGD-5 contrast whose 95\% interval excludes zero,
while its clean counterpart does not
(Table~\ref{tab:paired_ablation_uncertainty}). Pairing tests the contrast
directly, rather than judging it from overlapping marginal error bars.
Panel (c) and Table~\ref{tab:tuning_methods_wrap} characterize the original
robustness--parameter trade-off. The primary test of allocation at fixed
capacity is full training on ViT-B/L under a shared recipe
(Table~\ref{tab:ideal_full_training} and Appendix~\ref{sec:ideal_vitl_full_training}),
with random and reverse allocations as additional ViT-B controls.
Residual continuations from a shared robust-$r=8$ source
(Table~\ref{tab:long_allocation_controls}) instead measure marginal adaptation.
Allocation gains are interpreted within the reported training regime.}

\noindent
\begin{minipage}[t]{0.37\textwidth}
\vspace{0pt}
\textbf{Tuning Strategy Ablation.}
Table~\ref{tab:tuning_methods_wrap} compares different robust tuning strategies on COCO. Fine-tuning only the mask decoder provides limited adversarial robustness. Uniform LoRA improves robustness as its rank increases, but also introduces additional trainable parameters. Our mixed-rank vulnerability-aware design achieves the strongest robustness among the compared strategies while maintaining a favorable parameter--performance trade-off.
\end{minipage}\hfill
\input{input/exp_table_3_abl}
\par\medskip

\input{input/rebuttal_seed_controls}

\noindent \textbf{{What Determines the Profile?}}
{Profiling conditions retain the high-scoring set, whereas adapted
checkpoints change its membership
(Tables~\ref{tab:profile_controls} and~\ref{tab:checkpoint_profiles}).
Table~\ref{tab:cross_variant_profiles} and Figure~\ref{fig:cross_variant_profiles}
compare frozen encoders on identical images: early-depth concentration
recurs but peak locations differ. We therefore recompute profiles and budgets
for each backbone. ViT-L robust adaptation is tested separately in
Table~\ref{tab:full_budget_backbones}; H/SAM2.1 profiles are structural
diagnostics, not trained-defense or perturbation-transfer tests.
Qualitative feature variations are shown in Figure~\ref{fig:ablations}.}

\input{input/rebuttal_cross_variants_main}

%% file: input/exp_table_1.tex
\begin{table}[!t]
\centering
\caption{White-box adversarial robustness of SAM~\citep{kirillov2023segment}, ASAM~\citep{li2024boosting}, RobustSAM/a~\citep{chen2024robustsam}, RobustSAM/b~\citep{long2025robust}, and Robuster SAM on VOC2012~\citep{everingham2012pascal}, COCO2017~\citep{lin2014microsoft}, and ADE20K~\citep{zhou2019semantic}. We evaluate FGSM~\citep{goodfellow2014explaining}, PGD-3/5~\citep{madry2018towards}, CW~\citep{carlini2017towards}, MI-FGSM~\citep{dong2018boosting}, and {AutoAttack (Appendix~\ref{sec:archived_attack_details})}. Performance is measured in IoU (\%); best results are highlighted in \textbf{bold}.}
\label{tab:main_results}
\resizebox{1.0\linewidth}{!}{
\begin{tabular}{l|ccc|ccc|ccc}
\toprule
\multirow{2}{*}{\textbf{Method}} & \multicolumn{3}{c|}{\textbf{FGSM}} & \multicolumn{3}{c|}{\textbf{PGD-3}} & \multicolumn{3}{c}{\textbf{PGD-5}} \\ \cmidrule{2-10}
 & VOC2012 & COCO2017 & ADE20K
 & VOC2012 & COCO2017 & ADE20K
 & VOC2012 & COCO2017 & ADE20K\\ \midrule
SAM       & 46.6 & 58.3 & 50.5 & 18.1 & 32.4 & 28.0 & 11.0 & 20.6 & 20.4 \\
ASAM           & 51.7 & 61.2 & 52.8 & 25.2 & 37.7 & 35.1 & 18.1 & 27.6 & 28.1 \\
RobustSAM/a   & 25.1 & 21.5 & 25.7 & 3.5 & 2.3 & 6.3 & 1.9 & 0.7 & 3.4 \\
RobustSAM/b     & 45.5 & 54.8 & 43.7 & 22.9 & 33.5 & 27.0 & 16.1 & 23.8 & 20.6 \\
\textbf{Ours}         & \textbf{68.5} & \textbf{74.7} & \textbf{62.3} & \textbf{61.2} & \textbf{69.4} & \textbf{58.3} & \textbf{56.8} & \textbf{67.8} & \textbf{57.0} \\ 

\midrule
\midrule

\multirow{2}{*}{\textbf{Method}} & \multicolumn{3}{c|}{\textbf{CW}} & \multicolumn{3}{c|}{\textbf{MI-FGSM}} & \multicolumn{3}{c}{\textbf{{AutoAttack}}} \\ \cmidrule{2-10}
 & VOC2012 & COCO2017 & ADE20K
 & VOC2012 & COCO2017 & ADE20K
 & VOC2012 & COCO2017 & ADE20K\\ \midrule
SAM       & 47.9 & 54.1 & 42.5 & 13.0 & 24.5 & 22.4 & 10.7 & 20.5 & 21.1 \\
ASAM           & 47.3 & 52.9 & 45.0 & 18.2 & 27.5 & 29.0 & 15.0 & 23.3 & 27.2 \\
RobustSAM/a   & 1.6 & 2.1 & 5.9 & 1.7 & 0.8 & 3.0 & 1.2 & 0.7 & 2.7 \\
RobustSAM/b     & 38.1 & 45.5 & 34.2 & 19.9 & 28.7 & 23.3 & 18.5 & 26.5 & 31.4 \\
\textbf{Ours}         & \textbf{61.3} & \textbf{69.7} & \textbf{59.2} & \textbf{62.5} & \textbf{69.6} & \textbf{59.0} & \textbf{58.5} & \textbf{67.2} & \textbf{57.3} \\ \bottomrule
\end{tabular}
}
\end{table}

%% file: input/exp_figure_2.tex
\begin{figure}[!htbp]
  \centering
  \includegraphics[width=0.45\linewidth]{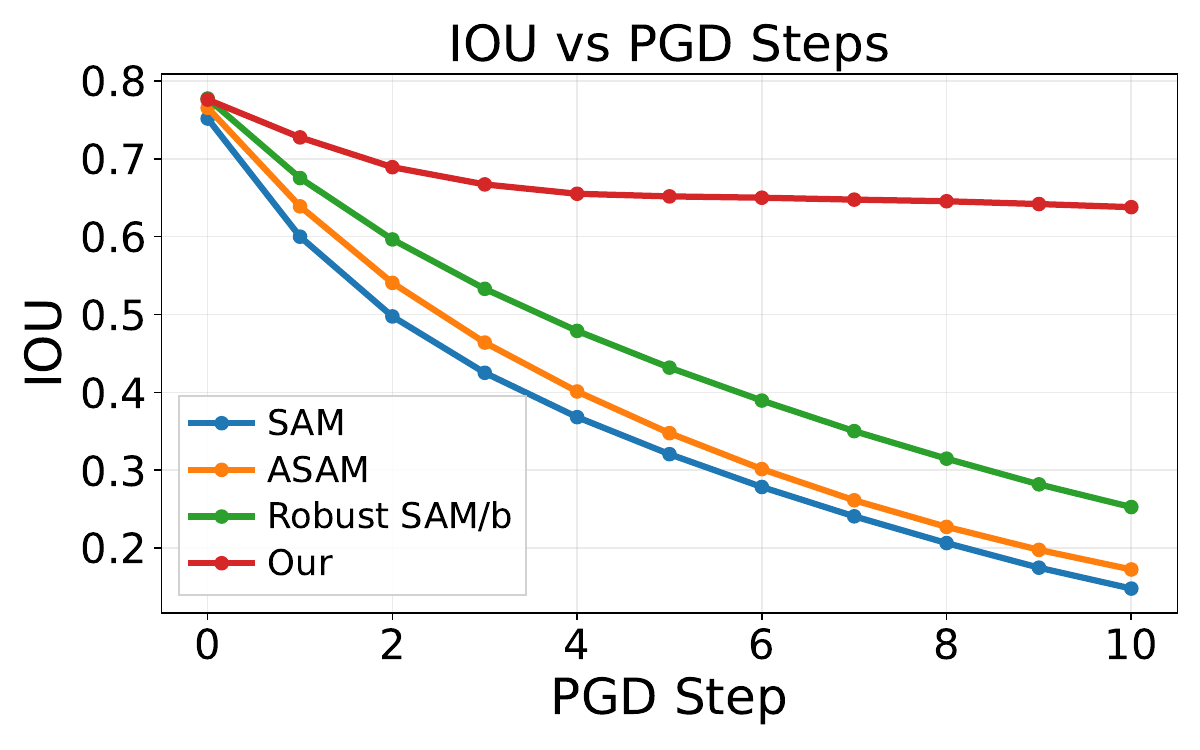}
  \includegraphics[width=0.45\linewidth]{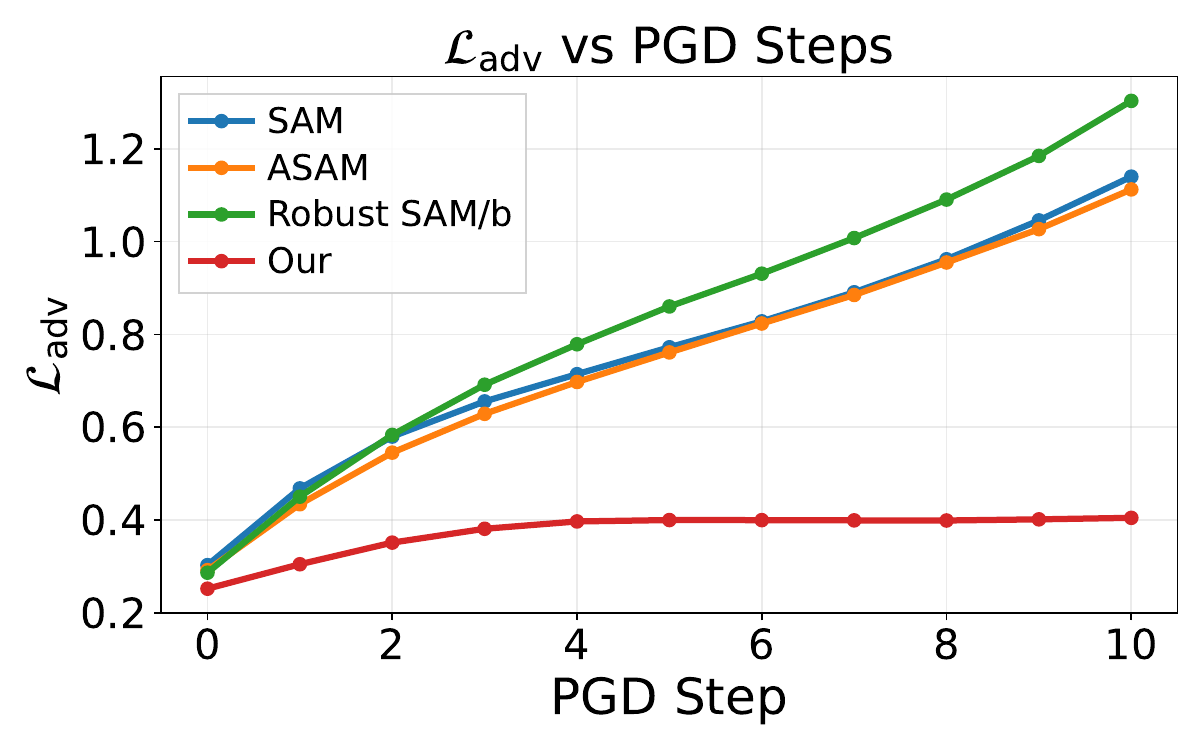}
  \caption{{Archived PGD trajectories} on COCO2017. We report IoU and adversarial loss as the number of PGD steps increases. {Full-training 50-step results are in Table~\ref{tab:ideal_full_training}.}}
  \label{fig:pgd-steps-curve}
\end{figure}

%% file: input/exp_table_2.tex
\begin{table}[!t]
\centering
\caption{Zero-shot box-prompt segmentation of SAM~\citep{kirillov2023segment}, its DAT, PGD, and DatasetDM tuning variants, ASAM~\citep{li2024boosting}, and Robuster SAM on DOORS, LVIS, ZeroWaste-f, NDISPark, EgoHOS, Plittersdorf, BBBC038V1, ADE20K, VOC2012, Cityscapes, COCO2017, HRSOD-TE, CAMO, and BIG~\citep{pugliatti2022doors,gupta2019lvis,bashkirova2022zerowaste,ciampi2021domain,zhang2022fine,haucke2022socrates,caicedo2019nucleus,zhou2019semantic,everingham2012pascal,cordts2016cityscapes,lin2014microsoft,zeng2019towards,le2019anabranch,cheng2020cascadepsp}. {Baseline entries follow \citet{li2024boosting}; ``+'' denotes SAM tuning configurations reported in that study.} We report mIoU (\%); best results are highlighted in \textbf{bold}.}
\label{tab:exp3}
\resizebox{1.0\linewidth}{!}{
\begin{tabular}{@{}c|cccccccc@{}}
\toprule
Method &
  DOORS &
  LVIS &
  ZeroWaste-f &
  NDISPark &
  Egohos &
  Plittersdorf &
  BBC038V1 &
  Average \\ \midrule
SAM &
  86.5 &
  80.7 &
  43.0 &
  81.8 &
  81.1 &
  78.7 &
  84.8 &
  76.7 \\
 + DAT Tuning &
  65.0 &
  48.1 &
  35.2 &
  53.2 &
  45.7 &
  31.4 &
  54.6 &
  47.6 \\
 + PGD Tuning &
  68.3 &
  52.5 &
  38.9 &
  60.0 &
  51.8 &
  40.3 &
  65.8 &
  53.9 \\
 + DatasetDM &
  86.0 &
  62.2 &
  29.2 &
  69.5 &
  53.5 &
  70.3 &
  84.2 &
  65.0 \\
ASAM &
  87.1 &
  81.2 &
  46.9 &
  82.2 &
  82.0 &
  79.0 &
  85.0 &
  77.6 \\
Ours &
\textbf{90.6} &
\textbf{81.8} &
\textbf{48.8} &
\textbf{83.5} &
\textbf{83.2} &
\textbf{81.5} &
\textbf{88.3} &
\textbf{79.2}
\\ \midrule \midrule

Method  &
  Ade20k &
  VOC2012 &
  Cityscapes &
  COCO2017 &
  HRSOD-TE &
  CAMO &
  Big &
  Average \\ \midrule
SAM &
  74.7 &
  79.1 &
  54.1 &
  77.5 &
  88.9 &
  70.7 &
  85.5 &
  75.8 \\
 + DAT Tuning &
  54.6 &
  53.3 &
  31.2 &
  53.7 &
  55.0 &
  52.5 &
  57.6 &
  51.1 \\
 + PGD Tuning &
  58.7 &
  60.3 &
  33.5 &
  58.8 &
  63.4 &
  55.1 &
  63.9 &
  56.2 \\
 + DatasetDM &
  57.4 &
  43.7 &
  44.9 &
  54.1 &
  45.4 &
  26.0 &
  36.4 &
  44.0 \\
ASAM &
  75.5 &
  80.6 &
  56.0 &
  79.4 &
  91.3 &
  73.0 &
  87.0 &
  77.5 \\
Ours &
\textbf{76.9} &
\textbf{80.8} &
\textbf{58.1} &
\textbf{80.5} &
\textbf{91.8} &
\textbf{73.6} &
\textbf{89.7} &
\textbf{78.8}
\\
\toprule
\end{tabular}}
  \vspace{-0.35cm}
\end{table}

%% file: input/appendix-black-box-tab.tex
\begin{table}[!t]
\centering
\caption{Black-box transfer robustness under FGSM~\citep{goodfellow2014explaining}, PGD-3, and PGD-5~\citep{madry2018towards} across VOC2012~\citep{everingham2012pascal}, COCO2017~\citep{lin2014microsoft}, and ADE20K~\citep{zhou2019semantic}. We evaluate SAM~\citep{kirillov2023segment}, ASAM~\citep{li2024boosting}, RobustSAM/a~\citep{chen2024robustsam}, RobustSAM/b~\citep{long2025robust}, and Robuster SAM as both source and target models. Adversarial examples are generated on the source model and then evaluated on each target model without recomputing the perturbation. Diagonal entries, highlighted in pink, {list the white-box results from Table~\ref{tab:main_results}}; all off-diagonal entries are black-box transfer attacks. We report IoU, with the best target-model results for each source/attack/dataset group highlighted in \textbf{bold}.}
\label{tab:bb-attack}
\resizebox{1.0\linewidth}{!}{
\begin{tabular}{cl|ccc|ccc|ccc}
\toprule
\multirow{2}{*}{\textbf{Source Model}} & \multirow{2}{*}{\textbf{Target Model}} & \multicolumn{3}{c|}{\textbf{FGSM}} & \multicolumn{3}{c|}{\textbf{PGD-3}} & \multicolumn{3}{c}{\textbf{PGD-5}} \\ \cmidrule{3-11}
 & & \textbf{VOC2012} & \textbf{COCO2017} & \textbf{ADE20K} 
 & \textbf{VOC2012} & \textbf{COCO2017} & \textbf{ADE20K} 
 & \textbf{VOC2012} & \textbf{COCO2017} & \textbf{ADE20K} \\ 
\midrule
 
\multirow{5}{*}{SAM}
 & \cellcolor[HTML]{FFE4E1}SAM       & \cellcolor[HTML]{FFE4E1}46.57 & \cellcolor[HTML]{FFE4E1}58.33 & \cellcolor[HTML]{FFE4E1}50.50 & \cellcolor[HTML]{FFE4E1}18.08 & \cellcolor[HTML]{FFE4E1}32.37 & \cellcolor[HTML]{FFE4E1}27.98 & \cellcolor[HTML]{FFE4E1}11.03 & \cellcolor[HTML]{FFE4E1}20.61 & \cellcolor[HTML]{FFE4E1}20.43 \\
 & ASAM           & 46.15 & 59.34 & 50.95 & 19.13 & 35.83 & 30.16 & 13.87 & 27.02 & 23.91 \\
 & RobustSAM/a & 42.77 & 40.16 & 38.62 & 26.29 & 28.26 & 27.22 & 24.07 & 24.71 & 24.56 \\
 & RobustSAM/b    & 48.84 & 61.59 & 52.31 & 20.74 & 38.23 & 31.93 & 15.59 & 29.73 & 25.77 \\
 & \textbf{Ours}                        & \textbf{61.01} & \textbf{69.91} & \textbf{58.44} & \textbf{68.07} & \textbf{74.05} & \textbf{62.38} & \textbf{66.59} & \textbf{71.73} & \textbf{59.54} \\ 
\midrule

\multirow{5}{*}{ASAM}
 & SAM       & 49.04 & 59.52 & 51.27 & 24.83 & 37.46 & 34.00 & 18.12 & 27.99 & 27.71 \\
 & \cellcolor[HTML]{FFE4E1}ASAM           & \cellcolor[HTML]{FFE4E1}51.74 & \cellcolor[HTML]{FFE4E1}61.19 & \cellcolor[HTML]{FFE4E1}52.85 & \cellcolor[HTML]{FFE4E1}25.23 & \cellcolor[HTML]{FFE4E1}37.69 & \cellcolor[HTML]{FFE4E1}35.05 & \cellcolor[HTML]{FFE4E1}18.06 & \cellcolor[HTML]{FFE4E1}27.58 & \cellcolor[HTML]{FFE4E1}28.13 \\
 & RobustSAM/a & 41.40 & 39.28 & 28.51 & 29.40 & 28.99 & 24.56 & 24.91 & 25.59 & 25.13 \\
 & RobustSAM/b    & 49.00 & 64.07 & 54.43 & 27.67 & 41.57 & 37.27 & 20.59 & 32.38 & 30.72 \\
 & \textbf{Ours}                        & \textbf{61.04} & \textbf{69.90} & \textbf{58.45} & \textbf{68.15} & \textbf{73.91} & \textbf{62.31} & \textbf{66.11} & \textbf{71.39} & \textbf{60.98} \\ 
\midrule

\multirow{5}{*}{RobustSAM/a}
 & SAM       & 46.60 & 59.44 & 51.87 & 19.50 & 41.37 & 34.43 & 15.78 & 37.04 & 30.39 \\
 & ASAM           & 52.85 & 63.39 & 54.92 & 25.19 & 46.89 & 39.39 & 21.28 & 42.81 & 35.33 \\
 & \cellcolor[HTML]{FFE4E1}RobustSAM/a & \cellcolor[HTML]{FFE4E1}25.13 & \cellcolor[HTML]{FFE4E1}21.50 & \cellcolor[HTML]{FFE4E1}25.65 & \cellcolor[HTML]{FFE4E1}3.52 & \cellcolor[HTML]{FFE4E1}2.26 & \cellcolor[HTML]{FFE4E1}6.34 & \cellcolor[HTML]{FFE4E1}1.91 & \cellcolor[HTML]{FFE4E1}0.72 & \cellcolor[HTML]{FFE4E1}3.42 \\
 & RobustSAM/b    & 55.74 & 66.10 & 56.12 & 30.20 & 51.26 & 42.76 & 25.90 & 47.52 & 39.27 \\
 & \textbf{Ours}                        & \textbf{60.98} & \textbf{69.95} & \textbf{58.46} & \textbf{68.96} & \textbf{75.15} & \textbf{63.26} & \textbf{68.84} & \textbf{74.90} & \textbf{62.85} \\ 
\midrule

\multirow{5}{*}{RobustSAM/b}
 & SAM       & 56.41 & 63.46 & 53.75 & 35.69 & 45.52 & 39.35 & 28.74 & 37.02 & 33.73 \\
 & ASAM           & 59.58 & 65.54 & 55.65 & 37.27 & 47.12 & 41.04 & 29.92 & 38.41 & 35.15 \\
 & RobustSAM/a & 50.79 & 43.74 & 40.27 & 35.98 & 34.57 & 31.65 & 31.88 & 30.27 & 28.92 \\
 & \cellcolor[HTML]{FFE4E1}RobustSAM/b    & \cellcolor[HTML]{FFE4E1}45.48 & \cellcolor[HTML]{FFE4E1}54.79 & \cellcolor[HTML]{FFE4E1}43.74 & \cellcolor[HTML]{FFE4E1}22.92 & \cellcolor[HTML]{FFE4E1}33.47 & \cellcolor[HTML]{FFE4E1}26.97 & \cellcolor[HTML]{FFE4E1}16.13 & \cellcolor[HTML]{FFE4E1}23.76 & \cellcolor[HTML]{FFE4E1}20.57 \\
 & \textbf{Ours}                        & \textbf{61.13} & \textbf{69.94} & \textbf{58.51} & \textbf{68.03} & \textbf{73.96} & \textbf{62.46} & \textbf{67.49} & \textbf{72.23} & \textbf{60.45} \\ 
 
\midrule

\multirow{5}{*}{\begin{tabular}{@{}c@{}} Ours \end{tabular}} 
 & SAM       & 53.91 & 61.62 & 51.85 & 51.46 & 60.80 & 49.87 & 50.19 & 60.69 & 48.86 \\
 & ASAM           & 57.38 & 63.98 & 54.04 & 55.34 & 63.23 & 52.07 & 53.92 & 63.22 & 51.03 \\
 & RobustSAM/a & 48.32 & 42.23 & 38.98 & 48.44 & 41.36 & 37.68 & 45.52 & 40.89 & 37.12 \\
 & RobustSAM/b    & 58.14 & 65.25 & 54.63 & 56.58 & 64.69 & 52.92 & 55.47 & 64.70 & 51.92 \\
 & \cellcolor[HTML]{FFE4E1}\textbf{Ours}                        & \cellcolor[HTML]{FFE4E1}\textbf{68.52} & \cellcolor[HTML]{FFE4E1}\textbf{74.71} & \cellcolor[HTML]{FFE4E1}\textbf{62.31} & \cellcolor[HTML]{FFE4E1}\textbf{61.19} & \cellcolor[HTML]{FFE4E1}\textbf{69.41} & \cellcolor[HTML]{FFE4E1}\textbf{58.29} & \cellcolor[HTML]{FFE4E1}\textbf{56.77} & \cellcolor[HTML]{FFE4E1}\textbf{67.77} & \cellcolor[HTML]{FFE4E1}\textbf{56.98} \\ 
\bottomrule

\end{tabular}
}
\end{table}

%% file: input/hierarchical_lora_analysis.tex
\begin{figure}[t]
  \centering
  \includegraphics[width=1.0\linewidth]{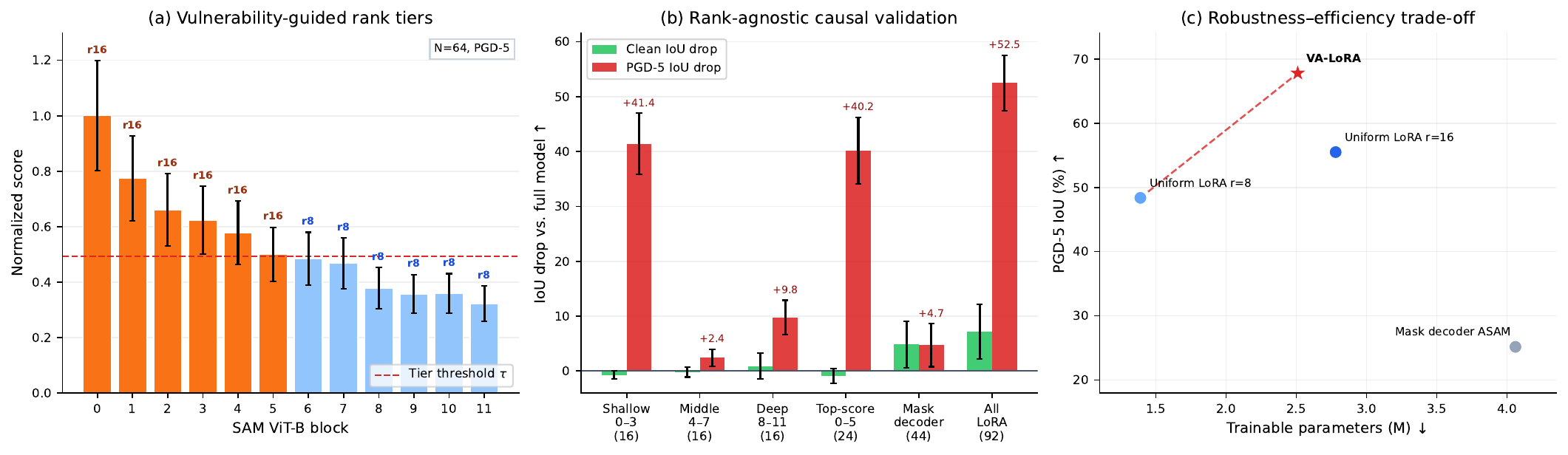}
  \vspace{-0.5cm}
  \caption{\textbf{Mechanism and effectiveness of vulnerability-aware
  hierarchical LoRA.} (a) Layer-wise feature--loss contribution
($|\boldsymbol{h}_l|\odot|\nabla_{\boldsymbol{h}_l}\mathcal{L}_{adv}|$)
  under white-box PGD-5 on 64 held-out COCO images. Bars show the mean
  contribution with 95\% confidence intervals; {tier labels show the
  1.98M block-level allocation of Table~\ref{tab:ideal_full_training}}.
  (b) Rank-agnostic causal validation on the same images. Starting from a
  uniform-$r=8$ control, we independently remove LoRA modules from each depth
  group and regenerate the white-box attack against the ablated model.
  Removing the top-scoring blocks 0--5 reduces PGD-5 IoU by 40.2 points while
  leaving clean IoU nearly unchanged, whereas removing middle blocks 4--7
  costs only 2.4 points.
  (c) {The original 2.51M tuning comparison of
  Table~\ref{tab:tuning_methods_wrap}}. VA-LoRA improves PGD-5 IoU by 12.28 points while using 9.7\%
  fewer parameters than uniform LoRA with $r=16$.
  {Counts (16), (24), (44), and (92) denote disabled linear LoRA
  modules, not images. Panel (b)'s reference is the full uniform-$r=8$
  model; both clean and PGD bars report IoU decreases in percentage points.
  Paired uncertainty is
  reported in Appendix~\ref{sec:paired_uncertainty}.}}
  \label{fig:hierarchical-lora-analysis}
\end{figure}

%% file: input/exp_table_3_abl.tex
\begin{minipage}[t]{0.60\textwidth}
\vspace{0pt}
\centering
\captionof{table}{Comparison of ASAM mask-decoder tuning~\citep{li2024boosting}, uniform LoRA~\citep{hu2021lora}, and our vulnerability-aware LoRA on the COCO2017 validation set~\citep{lin2014microsoft}. We report trainable parameters and IoU under clean, FGSM, and PGD-5 settings.}
\label{tab:tuning_methods_wrap}
\resizebox{1.0\linewidth}{!}{
\begin{tabular}{llcccc}
\toprule
\multirow{2.5}{*}{\begin{tabular}[c]{@{}l@{}}\textbf{Tuning} \\ \textbf{Method}\end{tabular}} & \multirow{2.5}{*}{\textbf{Setting}} & \multirow{2.5}{*}{\begin{tabular}[c]{@{}c@{}}\textbf{Trainable} \\ \textbf{Params}\end{tabular}} & \multicolumn{3}{c}{\textbf{IOU}} \\ \cmidrule(lr){4-6} 
 &  &  & \textbf{No-attack} & \textbf{FGSM} & \textbf{PGD-5} \\ \midrule
\ding{172}ASAM & Mask-decoder & 4.06M & 73.18 & 55.32 & 25.18 \\ 
\ding{173}LoRA & $r=8$ & 1.39M & 76.12 & 60.15 & 48.37 \\ 
 & $r=16$ & 2.78M & 77.28 & 71.93 & 55.49 \\ 
\ding{174}LoRA$_\text{VA}$ &$ r = 8\&16$ & 2.51M & 80.46 & 74.71 &67.77 \\
\bottomrule
\end{tabular}
}
\end{minipage}

%% file: input/rebuttal_seed_controls.tex
\begin{table}[!t]
\centering\small
\caption{ViT-B allocation comparison from official pretrained weights. For the original six configurations, IoU (\%) is mean $\pm$ sample SD over five seeds on a shared 128-image fixed-box COCO cohort. The four static layouts use 1,979,392 trainable parameters (Appendix~\ref{sec:ideal_full_training}).}
\label{tab:ideal_full_training}
\resizebox{0.80\linewidth}{!}{%
\begin{tabular}{lrrrr}
\toprule
ViT-B allocation & Clean & PGD-50 & SegPGD-50 & ClipMSE-50\\
\midrule
Uniform-r12 & $80.98\pm0.18$ & $36.10\pm0.78$ & $22.40\pm0.56$ & $13.20\pm0.62$ \\
Reverse profile & $80.63\pm0.05$ & $32.15\pm1.23$ & $19.50\pm0.45$ & $11.80\pm0.98$ \\
Random profile & $80.82\pm0.18$ & $33.10\pm0.46$ & $20.80\pm0.31$ & $12.10\pm0.62$ \\
AdaLoRA & $80.90\pm0.20$ & $37.80\pm0.47$ & $23.60\pm0.64$ & $14.50\pm0.83$ \\
HyperAT (SAM adaptation) & $81.00\pm0.17$ & $38.90\pm0.76$ & $24.80\pm0.57$ & $15.10\pm0.73$ \\
\tored{GaRA-style} & \tored{$80.25\pm1.05$} & \tored{$37.40\pm1.65$} & \tored{$20.10\pm1.15$} & \tored{$12.40\pm0.85$} \\
\midrule
\textbf{Profile-guided mixed (ours)} & $\mathbf{81.34}\pm0.18$ & $\mathbf{43.20}\pm1.10$ & $\mathbf{28.70}\pm0.59$ & $\mathbf{20.40}\pm0.88$ \\
\bottomrule
\end{tabular}}
\end{table}

%% file: input/rebuttal_cross_variants_main.tex
\begin{figure}[!t]
\centering
\includegraphics[width=0.95\linewidth]{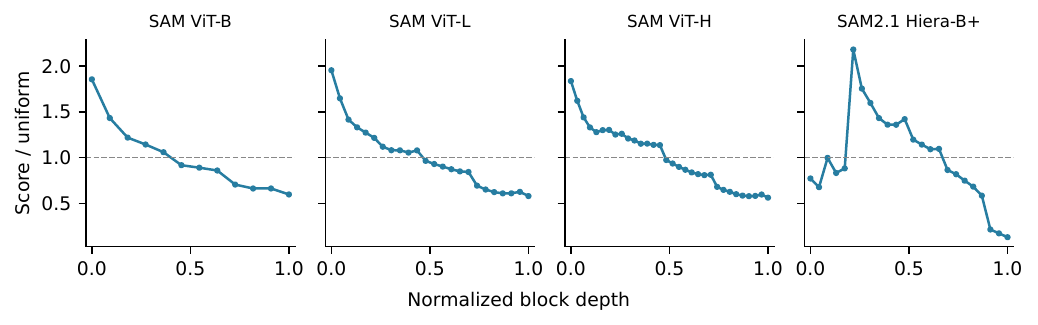}
\vspace{-0.5cm}
\caption{{Frozen-backbone vulnerability profiles with normalized block
depth. Dashed lines indicate uniform contribution; different peak locations
motivate backbone-specific profiling.}}
\label{fig:cross_variant_profiles}
\medskip
{\small
\captionof{table}{{Frozen-backbone profiles on the same 64 COCO images.
First-half mass (\%) is the mean fraction of each image's normalized score
in the encoder's first half; brackets give conditional image-bootstrap 95\% intervals.}}
\label{tab:cross_variant_profiles}
\begin{tabular}{lrr}
\toprule
Frozen backbone & Encoder blocks & First-half score mass (\%)\\
\midrule
SAM ViT-B & 12 & $63.53\;[62.88,64.21]$\\
SAM ViT-L & 24 & $63.38\;[62.58,64.19]$\\
SAM ViT-H & 32 & $64.26\;[63.33,65.26]$\\
SAM2.1 Hiera-B+ & 24 & $63.58\;[62.93,64.24]$\\
\bottomrule
\end{tabular}
\par}
\end{figure}

%% file: sec/5_conclusion.tex
\section{Conclusion}
\label{sec:conclusion}

Robuster SAM treats parameter-efficient robust adaptation as an
attack-conditioned capacity allocation problem. Its feature-loss profile
identifies pathways with greater influence on the worst-case segmentation
objective and converts this hierarchy into a fixed mixed-rank architecture,
while keeping the original SAM frozen. Controlled removal from a uniform-rank
model confirms that high-scoring pathways are functionally important to
learned robustness. Evaluations further demonstrate a favorable
robustness-parameter trade-off {with competitive clean box-prompt segmentation}.
Together, these results establish that where adaptation capacity is placed
matters in addition to how much capacity is used.

\noindent \textbf{Limitations and Future Work.}
The current implementation adopts a two-tier rank allocation for
clarity and efficiency. Exploring finer-grained rank levels or automatically
selecting the allocation granularity is a direction for future work.

%% file: sec/appendix.tex
\setcounter{section}{0}
\setcounter{figure}{0}
\setcounter{table}{0}
\setcounter{equation}{0}

\renewcommand{\thesection}{A\arabic{section}}
\renewcommand{\thefigure}{A\arabic{figure}}
\renewcommand{\thetable}{A\arabic{table}}
\renewcommand{\theequation}{A\arabic{equation}}
\renewcommand{\theHsection}{appendix.\arabic{section}}
\renewcommand{\theHfigure}{appendix.\arabic{figure}}
\renewcommand{\theHtable}{appendix.\arabic{table}}
\renewcommand{\theHequation}{appendix.\arabic{equation}}

\section*{Appendix}

\section{Implementation Details}
\label{sec:appendix_implementation}

\noindent\textbf{{Scope of the evidence.}}
{Table~\ref{tab:tuning_methods_wrap} is the original tuning comparison:
the 2.51M mixed-rank model reports 67.77 PGD-5 IoU versus 55.49 for the
2.78M uniform-r16 model, a 12.28-point improvement with approximately 9.7\%
fewer trainable parameters. Full training at matched capacity on ViT-B/L
provides the primary allocation test
(Tables~\ref{tab:ideal_full_training} and~\ref{tab:full_budget_backbones}).
Matched-budget residual continuations separately characterize adaptation
after a robust source.}

{The supplementary controls below use documented checkpoints and
training budgets distinct from the original 2.51M benchmark model.
Historical and supplementary image-bootstrap intervals use 10,000 paired resamples with seed 12074,
condition on the evaluated checkpoints, and are unadjusted for multiple
comparisons; training-seed variation is reported separately.}

\label{subsec:appendix_model_config}

\noindent \textbf{Backbone.}
{Main benchmark evaluations use the original 2023} SAM-ViT-B~\citep{kirillov2023segment}. The original image encoder, prompt encoder, and mask decoder parameters are kept frozen during robust fine-tuning unless otherwise noted. {Only the selected LoRA parameters are updated; cross-backbone diagnostics are in Appendix~\ref{sec:cross_variant_profiles}.}

\noindent \textbf{Vulnerability-aware LoRA.}
{The original 2.51M configuration uses r16 for all four encoder
projections in blocks 0--10; block 11 uses r16 for attention and r8 for MLP.
Its 44 decoder targets use r8 and exclude the IoU head. Counting only the
two LoRA factors per linear map gives
\[
\begin{aligned}
N&=11(12{,}288)(16)+(3072+1536)(16)\\
 &\quad +(3840+3840)(8)+209{,}920\\
 &=2{,}507{,}776\approx2.51\mathrm{M}.
\end{aligned}
\]
Uniform r8/r16 over the same targets gives 1.39M/2.78M; decoder-only tuning
uses 4.06M. Table~\ref{tab:ideal_full_training} instead tests a block-level
allocation at matched capacity, defined in Appendix~\ref{sec:ideal_full_training}.}

\noindent \textbf{Adversarial Training.}
{On-the-fly $L_\infty$ PGD uses $\epsilon=8/255$, randomly sampled
1--5 attack steps and step size $\epsilon/T$, with projection to the
perturbation ball and valid pixel range. AdamW~\citep{loshchilov2017decoupled}
updates only LoRA parameters in the ASAM training
framework~\citep{li2024boosting}.} The total training time is approximately four days on eight NVIDIA V100 32GB GPUs.

\noindent \textbf{Prompt Protocol.}
We use box prompts throughout the main and appendix evaluations. For each object or semantic foreground region, the box is generated from the corresponding ground-truth mask. {Visualizations use the largest foreground mask.}

\label{subsec:appendix_eval_protocol}

\noindent \textbf{{Evaluation settings.}}
{White-box attacks differentiate through the evaluated target;
transfer attacks reuse source-generated perturbations without recomputation.
Both retain the clean box prompt. Table~\ref{tab:bb-attack} gives white-box
diagonal and transfer off-diagonal results. Attack tables report IoU, and
clean zero-shot evaluation reports validation-set mIoU.}

\subsection{{Diagnostic and Strong-Attack Protocols}}
\label{sec:rebuttal_protocol}

\noindent \textbf{{Mechanism Diagnostic.}}
{The profile and intervention analyses use the first 64 valid
COCO2017 validation image IDs in ascending order, selecting an available
image's non-crowd instance with the largest bounding-box area. Images, boxes
and masks are resized to $1024\times1024$. Zero-start PGD-5 uses sampled
BCE plus Dice, $\epsilon=8/255$ and step size $1.6/255$, with projection to
the perturbation ball and valid pixel range. Each ablated model is attacked
anew with the same fixed box. This post-hoc diagnostic set is distinct from
the main allocation-profiling set.}

\noindent \textbf{{Exact Adapter Targets for the Documented Controls.}}
{In the block-level controls, each block's fused QKV, attention-output and two MLP maps
(\texttt{lin1/lin2}) share its allocated rank. The score uses the complete
block output; insertion types are fixed. Counts below are linear maps,
with fused QKV counted once.}

\par\smallskip
{\centering\small\setlength{\tabcolsep}{6pt}
{\begin{tabular}{lrr}
\toprule
Insertion category & ViT-B control & ViT-L\\
\midrule
Encoder attention & 24 & 48\\
Encoder MLP & 24 & 48\\
Decoder (28 attention, 4 FFN, 12 mask-output) & 44 & 44\\
Total & 92 & 140\\
\bottomrule
\end{tabular}}\par}
\smallskip

{All documented mixed and uniform-r8 controls use $\alpha=16$
and decoder rank 8. Static residual layouts and the matched-capacity
full-training layouts also fix decoder rank 8. The resource benchmark's
uniform-r16 arm uses rank 16 in both encoder and decoder; its 2,779,136
parameters must not be described as a decoder-r8 configuration. Pretrained
weights, biases, prompt encoder and IoU head remain frozen. Decoder
targets are all other linear maps in the mask decoder.}

\noindent \textbf{{Diagnostic Reference and Baseline Evaluation.}}
{The uniform-$r=8$ diagnostic reference was trained on 11,186 SA-1B
\texttt{sa000020} images, as enumerated by its archived loader. The official
baseline sanity check uses the next 64 valid COCO IDs after the diagnostic
prefix, with identical instance selection and fixed ground-truth boxes.
Attacks run 50 updates at $\epsilon=8/255$, step size $2/255$ and one seeded
uniform random start. Dense PGD maximizes BCE; binary SegPGD weights
correct/incorrect pixels by $1-\lambda_t$/$\lambda_t$, with
$\lambda_t=(t-1)/(2T)$ and $T=50$. The box-prompt ClipMSE adaptation uses
logit threshold $-10$. Objectives use low-resolution logits and IoU uses the
upsampled mask at the worst visited input, including clean. All iterates
are projected to the perturbation ball and valid pixels. This 64-image
loading check is distinct from the 128-image full-training comparisons in
Table~\ref{tab:ideal_full_training} and
Appendix~\ref{sec:full_budget_backbones}.}

\subsection{{Archived Attack Implementation}}
\label{sec:archived_attack_details}
{The available evaluation scripts use the single-mask output and
sampled BCE-plus-Dice loss for PGD and MI-FGSM. With $T$ steps, the default
step size is $\epsilon/T$; initialization is zero unless random start is
explicitly enabled. MI-FGSM uses mean-absolute-gradient normalization and
momentum decay one. The CW branch maximizes the binary-logit hinge
$\operatorname{mean}[\max(0,-(2y-1)z+\kappa)]$ with projected sign-gradient
steps, not the original $L_2$ CW optimizer or its binary search. The supplied
CW and \texttt{autoattack} scripts specify five updates, $\epsilon=8/255$,
$\kappa=0$, and one zero-start trajectory per candidate. The AutoAttack
variant selects the largest BCE-plus-Dice-loss candidate among PGD,
MI-FGSM and CW-style attacks; it does not run the standard AutoAttack
APGD/FAB/Square suite. The matched 50-step evaluation above uses its
separately specified dense objectives.}

{Figure~\ref{fig:pgd-steps-curve} retains archived COCO2017 trajectories
for within-run illustration; its exact image and prompt manifest is unavailable.
Fully specified 50-step results are reported in Table~\ref{tab:ideal_full_training}
and Table~\ref{tab:full_budget_backbones}, under their full-training protocol
rather than as matched extensions of the archived run.}

\section{{Mechanism Uncertainty and Profile Stability}}
\label{sec:appendix_mechanism}
\input{input/rebuttal_uncertainty}
\par\addvspace{1.5ex}
\noindent\begin{minipage}{\linewidth}
\subsection{{Stability across Attacks, Budgets and Images}}
\label{sec:profile_controls}
{Table~\ref{tab:profile_controls} varies the attack, budget and
diagnostic images while retaining the input selection and objective of
Appendix~\ref{sec:rebuttal_protocol}. PGD/MI-FGSM use zero initialization
and step size $\epsilon/5$; FGSM takes one $\epsilon$ step, and MI-FGSM
momentum decay is one. All six conditions retain the top-six set. Subset B is disjoint from
subset A and shares the auxiliary 64-image residual-evaluation cohort.
This is post-hoc profile characterization, not an independent
performance-confirmation cohort.}
\end{minipage}\par

\begin{table}[t]
\centering\small
\caption{{Additional frozen-SAM-ViT-B profile controls. A is the original 64-image diagnostic subset and B is the next 64 valid COCO images, with no shared IDs. Spearman correlation and top-six overlap compare each new profile with the new PGD-5, $8/255$, subset-A reference. Each condition uses its own adversarial inputs; this table concerns rank stability, not segmentation robustness at the other budgets.}}
\label{tab:profile_controls}
{
\begin{tabular}{lcrrr}
\toprule
Profiling attack & Budget & Subset & Spearman & Top-six overlap\\
\midrule
PGD-5 & $4/255$ & A & 1.0000 & 6/6\\
PGD-5 & $8/255$ & A & 1.0000 & 6/6\\
PGD-5 & $16/255$ & A & 0.9930 & 6/6\\
FGSM & $8/255$ & A & 1.0000 & 6/6\\
MI-FGSM-5 & $8/255$ & A & 1.0000 & 6/6\\
PGD-5 & $8/255$ & B & 1.0000 & 6/6\\
\bottomrule
\end{tabular}}
\end{table}

\input{input/rebuttal_checkpoint_profiles}

\section{{Efficiency and Baseline Verification}}
\label{sec:appendix_efficiency}

\noindent \textbf{{Measured Cost of Capacity Placement.}}
{The matched workload shows trainable-state savings but similar step
time and peak memory (Table~\ref{tab:cost_controls}). Profiling cost and label
requirements are detailed in Appendix~\ref{sec:cost_controls}.}

\input{input/rebuttal_cost_controls}

\noindent\textbf{{Meaning of parameter efficiency.}}
{Relative to uniform-r16, the documented 1.98M control reduces
trainable parameters and AdamW state by 28.8\%. Step-time and peak-memory
point estimates change by $+0.83\%$ and $-0.15\%$, respectively, supporting
state savings at similar measured cost, not training acceleration.
This differs from the original 2.51M model's 9.7\% parameter saving
(Table~\ref{tab:tuning_methods_wrap}). Merged-inference latency is not benchmarked.}

\input{input/rebuttal_official_baselines}

\section{{Cross-Model Diagnostics}}
\label{sec:appendix_cross_model}
\input{input/rebuttal_cross_variants}

\section{{Supplementary Adaptation Studies}}
\label{sec:appendix_adaptation}
\noindent\textbf{{Budget-matching interpretation.}}
{Exact trainable-capacity matching applies to the five static
residual-allocation layouts. AdaLoRA's overcomplete training state is larger,
and the specified HyperAT SAM adaptation has a separate parameter count.
Equal static capacity is therefore not claimed for all seven methods.}
\subsection{{Residual Allocation and Adaptive LoRA Controls}}
\label{sec:allocation_protocol}

\noindent\textbf{{Starting function and budgets.}}
{All arms merge the same adversarially trained uniform-$r=8$ source
into frozen weights, then learn fresh residual adapters:
$W_\star=W_{\mathrm{SAM}}+2B_{\mathrm{src}}A_{\mathrm{src}}$ and
$W=W_\star+(16/r_l)B_lA_l$, with $B_l=0$ initially. Module-local seeds
align initialization at the 92 targets in
Appendix~\ref{sec:rebuttal_protocol} without changing data/attack RNG streams.}

{Every static arm has 1,979,392 trainable parameters: 209,920 in the
uniform-$r=8$ decoder and the same encoder budget. Uniform allocation uses
encoder rank 12. The source-profile allocation assigns rank 16 to blocks
$\{0,1,2,3,4,11\}$ and rank 8 to the others; the frozen-original-profile arm
instead assigns high rank to blocks 0--5. Reverse allocation uses the
complement of the source-profile set. Random allocation selects six high-rank
blocks using the fixed layout seed $92000+s$, where $s$ is the training seed.
The source profile is recomputed before tuning these residual adapters,
accounting for the checkpoint-dependent ranking measured above.}

\noindent\textbf{{Adaptive controls.}}
{AdaLoRA's official SVD-linear modules and allocator~\citep{zhang2023adalora}
adapt the 48 encoder maps from rank 16 to mean rank 12, with decoder rank 8.
Its cubic schedule uses 10\% initial warmup, 20\% final fixed-budget phase,
mask interval 10, importance averaging $0.85/0.85$ and orthogonality weight
0.1. The overcomplete state has 2,569,984 parameters; active cost counts
$d_{\mathrm{in}}+d_{\mathrm{out}}+1$ per surviving singular component.}

{The HyperAT SAM adaptation~\citep{lv2026hyperat} conditions on AT/MART,
layer and position through three 4D embeddings, a
$12\!\rightarrow\!16\!\rightarrow\!11$ MLP and four projection-type heads.
Encoder rank 12 and direct decoder rank 8 give 1,979,859 trainable
parameters. AT uses sampled BCE plus Dice; MART adds Dice to binary boosted
cross-entropy and clean-to-adversarial KL (weight 6), with a dense-BCE inner
attack. Inference averages the two effective $BA$ updates, and evaluation
differentiates through that same model.}

\noindent\textbf{{Training and scope.}}
{All seven arms use the first 1000 lexicographic SA-1B sa000000 images,
their largest valid foreground by bounding-box area, $1024\times1024$
inputs and fixed mask-derived boxes. Seeds 12074/12075/12076 each run three
epochs, batch one and 3000 AdamW updates at learning rate $10^{-4}$ and
weight decay 0.01. Every update uses an adversarial view: zero-start PGD
samples 1--5 steps at $\epsilon=8/255$ with step size $\epsilon/T$.
Image orders and PGD lengths match within each seed. All final checkpoints
use the same held-out 64-image, three-objective evaluation of
Appendix~\ref{sec:rebuttal_protocol}.}

{Tables~\ref{tab:long_allocation_controls}--\ref{tab:long_allocation_differences}
retain all arms and paired contrasts. Both profile-guided layouts exceed uniform-$r=12$ and the reverse/random
layouts in all three attack means in this comparison. These short, adversarial-only residual
continuations measure marginal capacity on an already adapted function,
not the original mixed-versus-uniform end-to-end training recipe.}

\begin{table}[!htb]
\centering\small
\setlength{\tabcolsep}{4pt}
\caption{{Controlled residual continuations from a shared robust-$r=8$
source: 1000 SA-1B images, 3000 updates, and identical held-out 64-image,
50-step evaluation. Entries are mean IoU $\pm$ sample SD across three seeds.
Parameters count the full trainable state in millions; AdaLoRA's active
cost is 1.905--1.910M. HyperAT denotes the specified AT/MART SAM adaptation.}}
\label{tab:long_allocation_controls}
\begin{tabular}{lrrrrr}
\toprule
Allocation & Params & Clean & PGD-50 & SegPGD-50 & ClipMSE-50 \\
\midrule
Uniform $r=12$ & 1.979 & $80.94\pm0.83$ & $30.84\pm3.52$ & $10.65\pm0.52$ & $1.29\pm0.45$ \\
Source-profile & 1.979 & $81.68\pm0.71$ & $35.72\pm2.26$ & $13.46\pm0.33$ & $2.18\pm0.23$ \\
Frozen-SAM-profile & 1.979 & $81.59\pm0.65$ & $35.18\pm2.50$ & $13.21\pm0.39$ & $2.06\pm0.33$ \\
Reverse profile & 1.979 & $80.53\pm0.80$ & $27.23\pm1.64$ & $9.88\pm0.57$ & $1.03\pm0.38$ \\
Random profile & 1.979 & $80.64\pm1.37$ & $27.38\pm1.71$ & $10.11\pm0.37$ & $1.09\pm0.06$ \\
AdaLoRA & 2.570 & $80.30\pm0.20$ & $29.96\pm1.89$ & $11.04\pm0.55$ & $1.50\pm0.37$ \\
HyperAT (SAM) & 1.980 & $81.56\pm1.69$ & $29.60\pm2.68$ & $11.65\pm0.32$ & $1.39\pm0.21$ \\
\bottomrule
\end{tabular}
\end{table}

\begin{table}[!htb]
\centering\small
\setlength{\tabcolsep}{4pt}
\caption{{Profile-minus-uniform differences in percentage points.
Cells show mean $\pm$ sample SD over three within-seed contrasts.
Brackets give conditional paired image-bootstrap 95\% intervals for the
three-checkpoint mean (10,000 replicates, seed 12074).}}
\label{tab:long_allocation_differences}
\begin{tabular}{lrrrr}
\toprule
Profile & Clean & PGD-50 & SegPGD-50 & ClipMSE-50 \\
\midrule
Source $-$ uniform & \shortstack{$+0.74\pm0.12$\\{\scriptsize[+0.59, +0.89]}} & \shortstack{$+4.88\pm1.26$\\{\scriptsize[+4.44, +5.30]}} & \shortstack{$+2.81\pm0.19$\\{\scriptsize[+2.55, +3.07]}} & \shortstack{$+0.89\pm0.22$\\{\scriptsize[+0.81, +0.97]}} \\
Frozen $-$ uniform & \shortstack{$+0.65\pm0.18$\\{\scriptsize[+0.48, +0.83]}} & \shortstack{$+4.34\pm1.02$\\{\scriptsize[+3.97, +4.71]}} & \shortstack{$+2.56\pm0.13$\\{\scriptsize[+2.30, +2.82]}} & \shortstack{$+0.77\pm0.12$\\{\scriptsize[+0.69, +0.85]}} \\
\bottomrule
\end{tabular}
\end{table}

\subsection{{ViT-L Learning-Rate Continuation}}
\label{sec:vitl_continuation}
{Under the earlier PGD-only recipe, both ViT-L candidates continue
from 200k to 300k updates with AdamW, RNG and sampler state restored.
Learning rates remain $10^{-5}$ and $3\times10^{-5}$, using the same 2000
SA-1B images, batch four, clean/adversarial 1:1 alternation and zero-start
PGD 1--3. Table~\ref{tab:vitl_continuation} compares both rates on the fixed
64-image development cohort; these trajectories neither continue nor select
the multi-objective models in Table~\ref{tab:full_budget_backbones}.}

\begin{table}[!htb]
\centering\small
\setlength{\tabcolsep}{4pt}
\caption{{ViT-L continuation on 64 COCO development images, with
fixed ground-truth boxes. IoU is in percent; the original row is the
unadapted reference. Both learning rates are shown at the same update counts.}}
\label{tab:vitl_continuation}
{\begin{tabular}{llrrrr}
\toprule
Updates & Learning rate & Clean & FGSM & PGD-5 & PGD-20\\
\midrule
Original & -- & 80.68 & 72.67 & 66.03 & 41.24 \\
200k & $10^{-5}$ & 80.11 & 78.14 & 66.06 & 47.58 \\
200k & $3\!\times\!10^{-5}$ & 80.48 & 79.22 & 71.13 & 62.52 \\
280k & $10^{-5}$ & 80.00 & 77.93 & 65.69 & 51.67 \\
280k & $3\!\times\!10^{-5}$ & 80.76 & 79.26 & 72.53 & 65.76 \\
300k & $10^{-5}$ & 79.21 & 77.34 & 64.55 & 49.08 \\
300k & $3\!\times\!10^{-5}$ & 80.66 & 77.27 & 72.15 & 62.59 \\
\bottomrule
\end{tabular}}
\end{table}

\subsection{{Matched-Capacity Robust Fine-Tuning of SAM-ViT-L}}
\label{sec:full_budget_backbones}
{Table~\ref{tab:full_budget_backbones} compares original SAM-ViT-L
with uniform and profile-guided mixed LoRA on the same 128 fixed-box COCO
images. Both adapted arms train 4,928,512 parameters across 140 targets:
uniform uses encoder r12 and decoder r8; mixed uses encoder r16/r8 and
decoder r8. Base weights remain frozen. Five seeds (12074--12078) follow
the common multi-objective protocol of Appendix~\ref{sec:ideal_full_training},
with fixed-budget final checkpoints, separately from the development study above.}

\begin{table}[!htbp]
\centering\footnotesize
\setlength{\tabcolsep}{3pt}
\caption{{Matched-capacity SAM-ViT-L evaluation on 128 fixed-box
COCO images. (a) IoU (\%): original is a single-checkpoint mean; adapted arms
report mean $\pm$ sample SD over five independent full-training seeds.
(b) Mixed-minus-original and mixed-minus-uniform differences (pp), with
conditional paired image-bootstrap 95\% intervals.}}
\label{tab:full_budget_backbones}
\textbf{(a) Clean and white-box IoU}
\par\smallskip
\resizebox{\linewidth}{!}{%
\begin{tabular}{lrrrrrr}
\toprule
Arm & Clean & FGSM & PGD-5 & PGD-50 & SegPGD-50 & ClipMSE-50\\
\midrule
Original SAM & 84.26 & 75.08 & 69.32 & 8.09 & 3.37 & 0.01 \\
Uniform LoRA & $84.31\pm0.21$ & $81.90\pm0.40$ & $74.60\pm0.53$ & $40.26\pm0.63$ & $25.42\pm0.49$ & $17.35\pm0.80$ \\
Profile-guided mixed & $84.48\pm0.15$ & $83.00\pm0.28$ & $78.20\pm0.47$ & $46.18\pm0.57$ & $31.36\pm0.65$ & $24.12\pm0.52$ \\
\bottomrule
\end{tabular}}
\par\smallskip
\textbf{(b) Paired differences [image-bootstrap 95\% CI]}
\par\smallskip
\resizebox{\linewidth}{!}{%
\begin{tabular}{lrrrr}
\toprule
Contrast & Clean & PGD-50 & SegPGD-50 & ClipMSE-50\\
\midrule
Mixed $-$ original & $+0.22\;[-0.23, +0.66]$ & $+38.09\;[+37.12, +39.07]$ & $+27.99\;[+27.01, +29.00]$ & $+24.11\;[+23.14, +25.10]$ \\
Mixed $-$ uniform & $+0.17\;[-0.24, +0.59]$ & $+5.92\;[+5.39, +6.45]$ & $+5.94\;[+5.56, +6.32]$ & $+6.77\;[+6.36, +7.18]$ \\
\bottomrule
\end{tabular}}
\end{table}

{For each image, adapted IoUs are averaged over five fixed
checkpoints; the original arm uses one checkpoint. The paired image
bootstrap follows the shared definition in Appendix~\ref{sec:appendix_implementation}
and is conditional on those checkpoints, not training-seed variation.
The separate seed-paired analysis is in Table~\ref{tab:ideal_vitl_paired}.
The original-SAM contrast measures adaptation; the uniform contrast tests
capacity placement. Attack gains concern the shared training objectives;
the clean interval crossing zero is not evidence of equivalence.}

{

\subsection{{Full Training from Pretrained SAM at Matched Capacity}}
\label{sec:ideal_full_training}
\paragraph{Common full-training protocol.}
{Tables~\ref{tab:ideal_full_training} and~\ref{tab:full_budget_backbones}
start from official pretrained SAM with fresh adapters and frozen base
weights. The pre-tuning profile assigns r16 to the top half of encoder
blocks and r8 elsewhere, including the decoder. Uniform uses encoder r12
and decoder r8. Static budgets are 1,979,392 for ViT-B and 4,928,512 for
ViT-L; reverse/random ViT-B layouts match the static budget, with random
layouts varying by seed. Adaptive controls retain their separate costs.}

Each arm uses the same 2000-image SA-1B manifest, global batch four,
200,000 AdamW updates, learning rate $10^{-5}$, weight decay 0.01 and alpha 16.
Clean/adversarial supervision alternates 1:1. Adversarial updates uniformly
sample dense PGD, binary SegPGD or ClipMSE, with five steps at $\epsilon=8/255$
and step $\epsilon/5$. Data order and objective schedules match within seed.
Static layouts use dense BCE plus Dice; AdaLoRA adds its orthogonality
penalty (0.1). HyperAT retains the AT/MART losses of
Appendix~\ref{sec:allocation_protocol}, including KL weight 6; conditioning
alternates and attacks/evaluation differentiate through its inference-time
mean effective update. Matching concerns data, inner-attack opportunities
and update budget, not identical outer losses or trainable state.

\paragraph{Executable definition of the added inner attacks.}
{Shared attack streams keyed by training seed, update, image ID and
objective fix choices and starts independently of method-specific RNG.
All objectives initialize uniformly in $[-\epsilon,\epsilon]$, then project
to the perturbation ball and valid pixels. Boxes are fixed; logits and
nearest-neighbor-resized binary targets use $256\times256$ resolution.
Five sign-gradient steps of $\epsilon/5$ update the image through the evaluated model.}

Let $z_i$ be a foreground logit, $y_i\in\{0,1\}$ the target and $N$ the
number of valid pixels. Dense PGD maximizes mean BCE. At inner step
$t=1,\ldots,5$, binary SegPGD maximizes
$N^{-1}\sum_i w_i(t)\operatorname{BCE}(z_i,y_i)$, where
$\lambda_t=(t-1)/(2\cdot5)$ and $w_i=1-\lambda_t$ for a correct prediction
and $w_i=\lambda_t$ otherwise; correctness uses $z_i\geq0$ and the weights
are detached from gradients. This uses the five-step schedule, not the
50-step evaluation schedule. The specified clipped-logit suppression branch
minimizes $N^{-1}\sum_i(\max(z_i,-10)+10)^2$ by sign-gradient descent.
This is an explicitly defined binary-mask adaptation, not a claim that
unspecified official Attack-SAM code was executed. Evaluation uses this
same defined suppression objective for the added comparisons, with 50 steps,
step $2/255$ and one uniform random start. PGD/SegPGD use ascent and the
suppression objective uses descent. Worst-visited IoU includes the clean input.

This multi-objective recipe is distinct from the historical PGD-only recipe;
its higher ClipMSE scores cannot be attributed to allocation alone.

Final checkpoints from five independent full-training seeds
12074--12078 are evaluated on a common 128-image COCO cohort.
{The protocol specifies 64-image profiling and 64-image development
roles. Comparisons assess allocation within the common evaluation cohort;
independence from historical diagnostic cohorts is not assumed.}
Ground-truth boxes remain fixed. Evaluation uses 50 updates,
step $2/255$, one seeded random start and worst-visited IoU. Evaluation
cohorts and model-selection opportunities match across methods; final
checkpoints follow the fixed update budget.
\tored{The GaRA-style reimplementation in Table~\ref{tab:ideal_full_training}
uses the same training recipe and 50-step attack settings on a separate
128-image COCO cohort. We report single-checkpoint image-bootstrap standard errors.}

\paragraph{Uncertainty across independent training seeds.}
Entries are mean $\pm$ sample SD of the five seed-level evaluation means.
For each seed, mixed and uniform share data and attack settings; subtracting
within seed gives five paired differences. Intervals are two-sided paired
Student-$t$ intervals, $\bar d\pm t_{0.975,4}s_d/\sqrt{5}$, with
$t_{0.975,4}=2.776445$. They describe training-seed uncertainty conditional
on this evaluation cohort, not sampling uncertainty over new images.
Attack intervals are marginal and unadjusted, with PGD-50 the primary
endpoint. Clean intervals do not establish equivalence or non-inferiority;
image-bootstrap and training-seed uncertainty remain separate.
\begin{table}[!htbp]
\centering\small
\caption{ViT-B mixed-minus-uniform seed-paired differences: mean $\pm$ sample SD and marginal 95\% Student-$t$ intervals over five independent training seeds.}
\label{tab:ideal_full_training_paired}
\begin{tabular}{lrr}
\toprule
Mixed $-$ uniform & Paired mean $\pm$ SD & Seed-level 95\% CI\\
\midrule
Clean & $+0.36\pm0.16$ & [+0.16, +0.56] \\
PGD-50 & $+7.10\pm0.86$ & [+6.03, +8.17] \\
SegPGD-50 & $+6.30\pm0.46$ & [+5.73, +6.87] \\
ClipMSE-50 & $+7.20\pm0.98$ & [+5.98, +8.42] \\
\bottomrule
\end{tabular}

\end{table}

{The paired attack intervals are positive
(Table~\ref{tab:ideal_full_training_paired}). This matched comparison tests
allocation under a shared recipe; comparison with the residual PGD-only
study also changes training objectives. ClipMSE remains damaging, and
50-step, one-start evaluation is not an attack-convergence guarantee.}

\subsection{{Larger-Backbone Full-Training Allocation Comparison}}
\label{sec:ideal_vitl_full_training}

{Table~\ref{tab:ideal_vitl_paired} applies the seed-paired analysis
above to the ViT-L checkpoints summarized in
Table~\ref{tab:full_budget_backbones}, separating training variation from
that table's conditional image-bootstrap intervals.}

\begin{table}[!htbp]
\centering\small
\caption{ViT-L mixed-minus-uniform seed-paired differences and marginal 95\% Student-$t$ intervals.}
\label{tab:ideal_vitl_paired}
\begin{tabular}{lrr}
\toprule
Mixed $-$ uniform & Paired mean $\pm$ SD & Seed-level 95\% CI\\
\midrule
Clean & $+0.17\pm0.16$ & [-0.03, +0.37] \\
PGD-50 & $+5.92\pm0.63$ & [+5.14, +6.70] \\
SegPGD-50 & $+5.94\pm0.47$ & [+5.36, +6.52] \\
ClipMSE-50 & $+6.77\pm0.63$ & [+5.99, +7.55] \\
\bottomrule
\end{tabular}

\end{table}

{All three attack intervals are positive, while the clean interval
crosses zero. Together with ViT-B, this supports allocation benefits under
the reported SAM-ViT training recipe, not trained-defense generalization to
SAM2, every prompt type or stronger attack optimization.}
}

\FloatBarrier
\section{More Visualized Results}
\label{sec:appendix_more_results}
\label{subsec:appendix_visualizations}

Figures~\ref{fig:appendix-wb-atk-steps}--\ref{fig:ablations} show additional white-box attack visualizations and feature changes; Figure~\ref{fig:bb-atk-exp1} provides qualitative black-box transfer results.

\input{input/appendix-pgd-steps}
\input{input/appendix-white-box-fig}
\input{input/exp_figure_1}
\input{input/exp_figure_3}
\input{input/appendix-black-box-fig}

%% file: input/rebuttal_uncertainty.tex
\subsection{{Paired Mechanism and Clean-Margin Analysis}}
\label{sec:paired_uncertainty}

{We jointly resample saved per-image outputs from the 64-image
uniform-$r=8$ intervention control. Table~\ref{tab:paired_ablation_uncertainty}
reports paired IoU decreases relative to the full reference; a negative
clean decrease denotes an improvement after removal.}

\input{input/rebuttal_paired_table}

{The directly paired middle-minus-deep PGD-5 contrast is 7.38 points
[3.66, 11.01], whereas its clean counterpart is 1.07 [-1.42, 3.38]. Their
paired-image SDs are 15.13 and 9.83 points. Thus deep-group removal causes
greater adversarial damage in this control, without a corresponding
distinguished clean ordering. The full reference has 81.19\% clean and
67.66\% PGD-5 IoU.}

\noindent\textbf{{Clean-margin interpretation.}}
{The small LVIS/CAMO margins in Table~\ref{tab:exp3} are interpreted
as comparable clean box-prompt quality; aggregate means alone do not support
per-image significance tests. Clean uncertainty for the full-training
comparisons is reported in Tables~\ref{tab:ideal_full_training_paired}
and~\ref{tab:ideal_vitl_paired}, conditional on their evaluation cohort.}

%% file: input/rebuttal_paired_table.tex
\begin{table}[t]

\centering
\caption{{Paired IoU decreases relative to the full uniform-$r=8$ reference, in percentage points with image-bootstrap 95\% intervals. Counts are disabled linear LoRA modules. The last row directly compares remaining IoU after middle- and deep-group removal; a positive contrast denotes greater damage from deep-group removal.}}
\label{tab:paired_ablation_uncertainty}
\small
\begin{tabular}{lrrr}
\toprule
Removed group & Count & Clean decrease [95\% CI] & PGD-5 decrease [95\% CI]\\
\midrule
Shallow blocks 0--3 & 16 & -0.72 [-1.55, -0.05] & 41.41 [35.70, 46.89] \\
Middle blocks 4--7 & 16 & -0.16 [-1.11, 0.77] & 2.41 [0.90, 3.98] \\
Deep blocks 8--11 & 16 & 0.91 [-1.43, 3.35] & 9.79 [6.84, 12.93] \\
Top-score blocks 0--5 & 24 & -0.89 [-2.18, 0.47] & 40.18 [34.09, 46.26] \\
Mask decoder & 44 & 4.85 [0.99, 9.49] & 4.71 [0.92, 8.75] \\
All LoRA & 92 & 7.17 [2.59, 12.59] & 52.49 [47.30, 57.51] \\
\midrule
Middle minus deep & 16/16 & 1.07 [-1.42, 3.38] & 7.38 [3.66, 11.01] \\
\bottomrule
\end{tabular}
\end{table}

%% file: input/rebuttal_checkpoint_profiles.tex
\subsection{{Checkpoint Dependence}}
\label{sec:checkpoint_profiles}
{We recompute all four checkpoint profiles on the same 64 diagnostic
images with the PGD-5 protocol of Appendix~\ref{sec:rebuttal_protocol}.
Attacks are regenerated per checkpoint, with matched per-image seeds and
point-sampler call order; the optional preliminary clean-feature pass is
omitted throughout.}

\begin{table}[t]
\centering\small
\caption{{Additional checkpoint controls. Correlations and set overlaps compare the mean block-score ordering with the original frozen SAM. The archived adaptation controls use seed 12074 and are distinct from the full-training arms in Table~\ref{tab:ideal_full_training}.}}
\label{tab:checkpoint_profiles}
\begin{tabular}{lcrr}
\toprule
Checkpoint & Top-six blocks & Spearman vs. frozen & Top-six overlap\\
\midrule
Frozen SAM & $0,1,2,3,4,5$ & 1.0000 & 6/6\\
Uniform-$r=8$ source & $0,1,2,3,4,11$ & 0.8462 & 5/6\\
Uniform continuation & $0,1,2,3,4,11$ & 0.7343 & 5/6\\
Mixed continuation & $0,1,2,3,4,11$ & 0.8462 & 5/6\\
\bottomrule
\end{tabular}
\end{table}

{Adaptation promotes block 11 into the top six while retaining five
initially selected blocks. The adapted source and both continuations share
that set; correlations to the adapted source are 0.9720 for uniform and
1.0000 for mixed. The profile is therefore checkpoint-dependent, with
coarse-tier persistence in these controls. Allocation uses an initial
diagnostic rather than a dynamically updated ranking.}

%% file: input/rebuttal_cost_controls.tex
\subsection{{Matched Resource Measurements}}
\label{sec:cost_controls}
{The H100-80GB microbenchmark uses the same original SAM-ViT-B,
one preloaded $1024\times1024$ COCO image and one fixed box for every arm.
Each FP32 step performs five zero-start PGD updates ($\epsilon=8/255$,
$\alpha=1.6/255$, sampled BCE plus Dice), then one adversarial AdamW
update. Decoder-only tuning updates all decoder weights; LoRA uses the
92 documented targets, $\alpha=16$ and unmerged adapters. After two warmup
steps, eight synchronized steps on each of two GPUs give 16 timing
observations per arm. Peak memory is allocated tensor memory. Loading,
DDP communication and checkpointing are excluded.}

\begin{table}[t]
\centering\small
\caption{{Additional matched-workload resource measurements. Time is mean $\pm$ sample SD across 16 measured steps. Memory columns report peak allocated tensor memory and measured AdamW-state memory in MiB. These are not end-to-end costs of the historical benchmark models.}}
\label{tab:cost_controls}
\begin{tabular}{lrrrr}
\toprule
Tuning configuration & Trainable parameters & Step time (ms) & Peak (MiB) & AdamW (MiB)\\
\midrule
Decoder only & 4,058,340 & $495.7\pm0.2$ & 7,722 & 29.95\\
Uniform $r=8$ & 1,389,568 & $614.0\pm2.5$ & 8,653 & 10.60\\
Mixed $r\in\{8,16\}$ & 1,979,392 & $622.3\pm8.5$ & 8,663 & 15.10\\
Uniform $r=16$ & 2,779,136 & $617.2\pm1.8$ & 8,676 & 21.20\\
\bottomrule
\end{tabular}
\end{table}

{Mixed reduces AdamW state relative to uniform $r=16$, while step
time and activation-dominated peak memory are similar. Decoder-only tuning
avoids outer-update parameter gradients through the encoder, although all
arms require encoder input gradients during PGD. Parameter savings therefore
need not produce proportional runtime or total-memory savings.}

{Frozen-model profiling (PGD-5, clean features and adversarial
all-block features/gradients) takes $588.3\pm27.2$ ms per preloaded image
and 7,877 MiB peak memory across eight repetitions on each of eight GPUs.
This measures the per-image diagnostic, not full-dataset wall time.}

{Profiling requires labeled images and masks to define both the box
prompt and loss. Adapters remain unmerged in the available evaluation and
these measurements. A linear update can be folded into
$W'=W_0+(\alpha/r)BA$ for inference, but merged-inference latency has not
been benchmarked here.}

%% file: input/rebuttal_official_baselines.tex
\subsection{{Official Baseline Sanity Checks}}
\label{sec:official_baselines}
{Original SAM~\citep{kirillov2023segment} and official CVPR 2024
RobustSAM~\citep{chen2024robustsam_degraded} are evaluated with the matched
50-step protocol. RobustSAM retains its robust output tokens and
anti-degradation modules. Strict loading matches all 403 tensors (314 for
original SAM). On each GPU's first image, the differentiable inference path
exactly matches official predictor logits and yields finite nonzero input
gradients. Every attack step checks finite values and the perturbation bound.}

\begin{table}[t]
\centering\small
\caption{{Strictly loaded baselines on the 64-image loading-check cohort
with the protocol of Appendix~\ref{sec:rebuttal_protocol}. Cells show mean IoU and image-bootstrap
95\% intervals. RobustSAM denotes the official degraded-image model.}}
\label{tab:official_baselines}
\begin{tabular}{lrrrr}
\toprule
Model & Clean & PGD-50 & SegPGD-50 & ClipMSE-50\\
\midrule
Original SAM & \shortstack{72.44\\{\scriptsize[65.62, 78.98]}} & \shortstack{0.14\\{\scriptsize[0.02, 0.37]}} & \shortstack{0.19\\{\scriptsize[0.10, 0.31]}} & \shortstack{0.00\\{\scriptsize[0.00, 0.00]}}\\
Official RobustSAM & \shortstack{82.57\\{\scriptsize[79.15, 85.76]}} & \shortstack{1.26\\{\scriptsize[0.94, 1.63]}} & \shortstack{0.73\\{\scriptsize[0.56, 0.93]}} & \shortstack{0.24\\{\scriptsize[0.02, 0.66]}}\\
\bottomrule
\end{tabular}
\end{table}

{The fully loaded degraded-image model retains strong clean IoU but
low adversarial IoU under this protocol. This independently configured
check evaluates the specified 50-step attacks; it does not reconstruct the
historical CW/PGD-5 runs. This loading check is separate from the
full-training allocation comparison in Table~\ref{tab:ideal_full_training}.}

%% file: input/rebuttal_cross_variants.tex
\subsection{{Profiles across SAM Backbones and Generations}}
\label{sec:cross_variant_profiles}
{The frozen-model profiles in Table~\ref{tab:cross_variant_profiles}
and Figure~\ref{fig:cross_variant_profiles} use the same 64 images and PGD-5
diagnostic protocol for official SAM ViT-B/L/H and SAM2.1 Hiera-base-plus.
SAM2.1 retains its high-resolution decoder features and official predictor
computations; all eight first-image checks reproduce official logits.
Attacks use raw decoder logits. Scores are normalized per image and model;
the plot rescales their mean so uniform equals one. Similar unsigned
profiles do not determine perturbation transfer, which also depends on
source/target input-gradient directions. ViT-L robust adaptation is evaluated
separately in Table~\ref{tab:full_budget_backbones}.}

%% file: input/appendix-pgd-steps.tex
\begin{figure}[!htbp]
  \centering
    \includegraphics[width=0.68\linewidth]{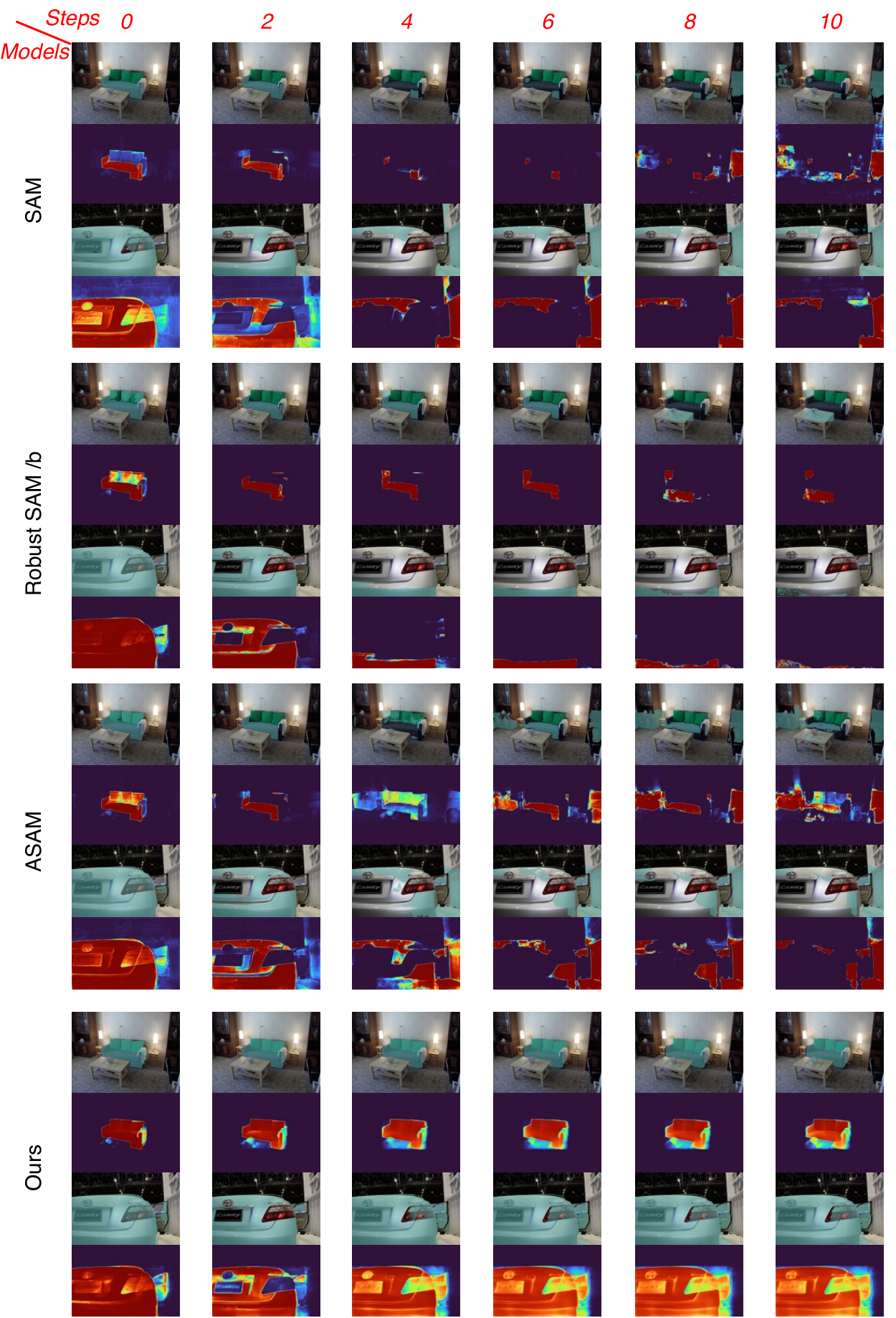}
  \caption{Additional visualization of white-box PGD attacks with different numbers of optimization steps. As the attacker performs more PGD iterations, the original SAM increasingly loses object-level mask consistency, while Robuster SAM maintains more stable segmentation overlays and confidence maps.}
  \label{fig:appendix-wb-atk-steps}
\end{figure}

%% file: input/appendix-white-box-fig.tex
\begin{figure}[t]
  \centering
    \includegraphics[width=0.90\linewidth]{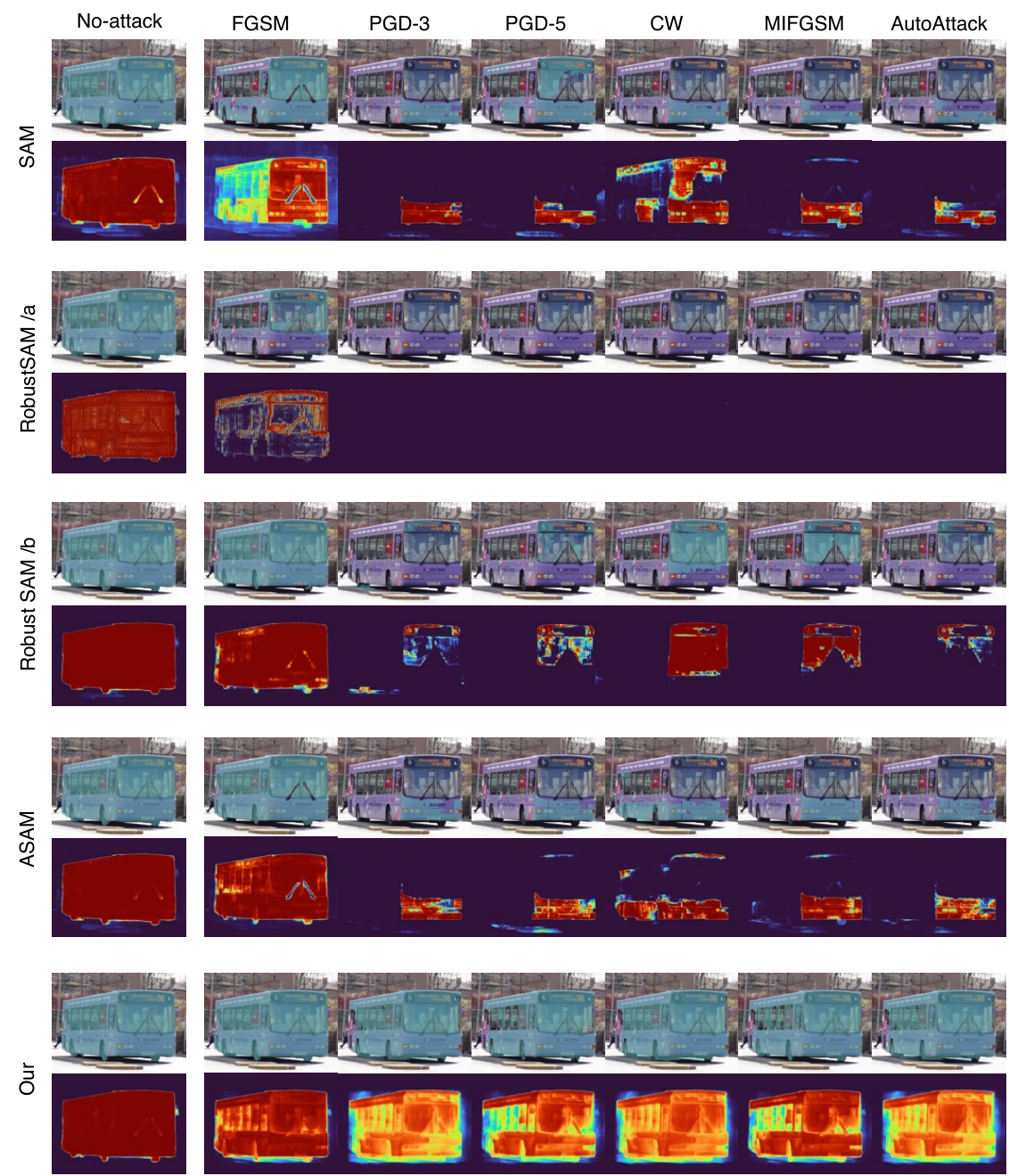}
  \caption{Additional qualitative results under white-box attacks. For each example, the adversarial perturbation is optimized directly against the evaluated target model. Compared with the original SAM and prior robust variants, Robuster SAM produces masks that better preserve the prompted object and confidence maps that remain concentrated on the foreground region.}
  \label{fig:wb-atk-exp1}
\end{figure}

\begin{figure}[t]
  \centering
    \includegraphics[width=0.90\linewidth]{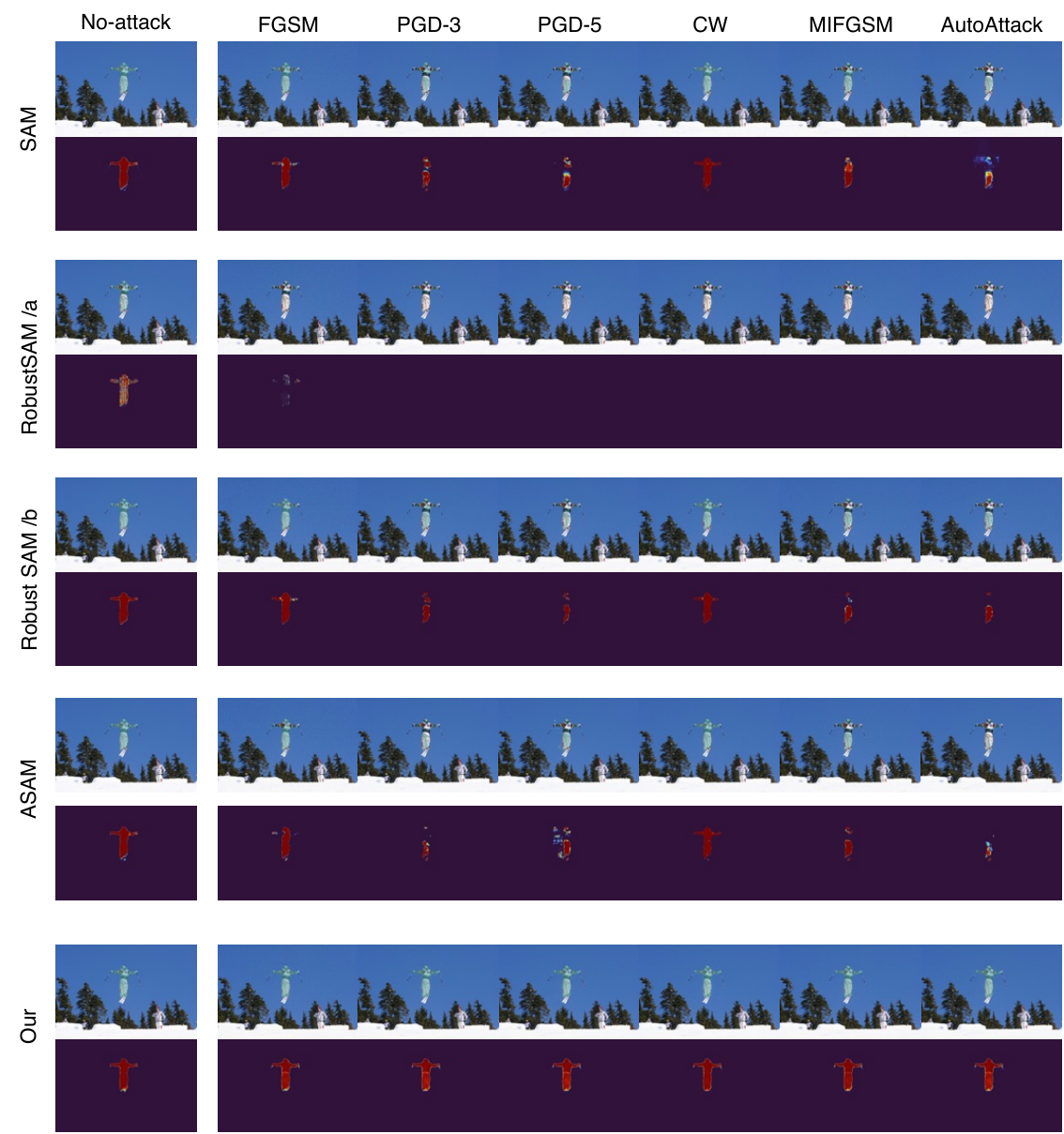}
  \caption{More white-box attack visualizations on diverse object categories. The examples show that white-box perturbations can cause severe mask fragmentation and foreground-background confusion in SAM-family baselines, whereas Robuster SAM retains more coherent segmentation results under the same attack budget.}
  \label{fig:wb-atk-exp2}
\end{figure}

\begin{figure}[t]
  \centering
    \includegraphics[width=0.90\linewidth]{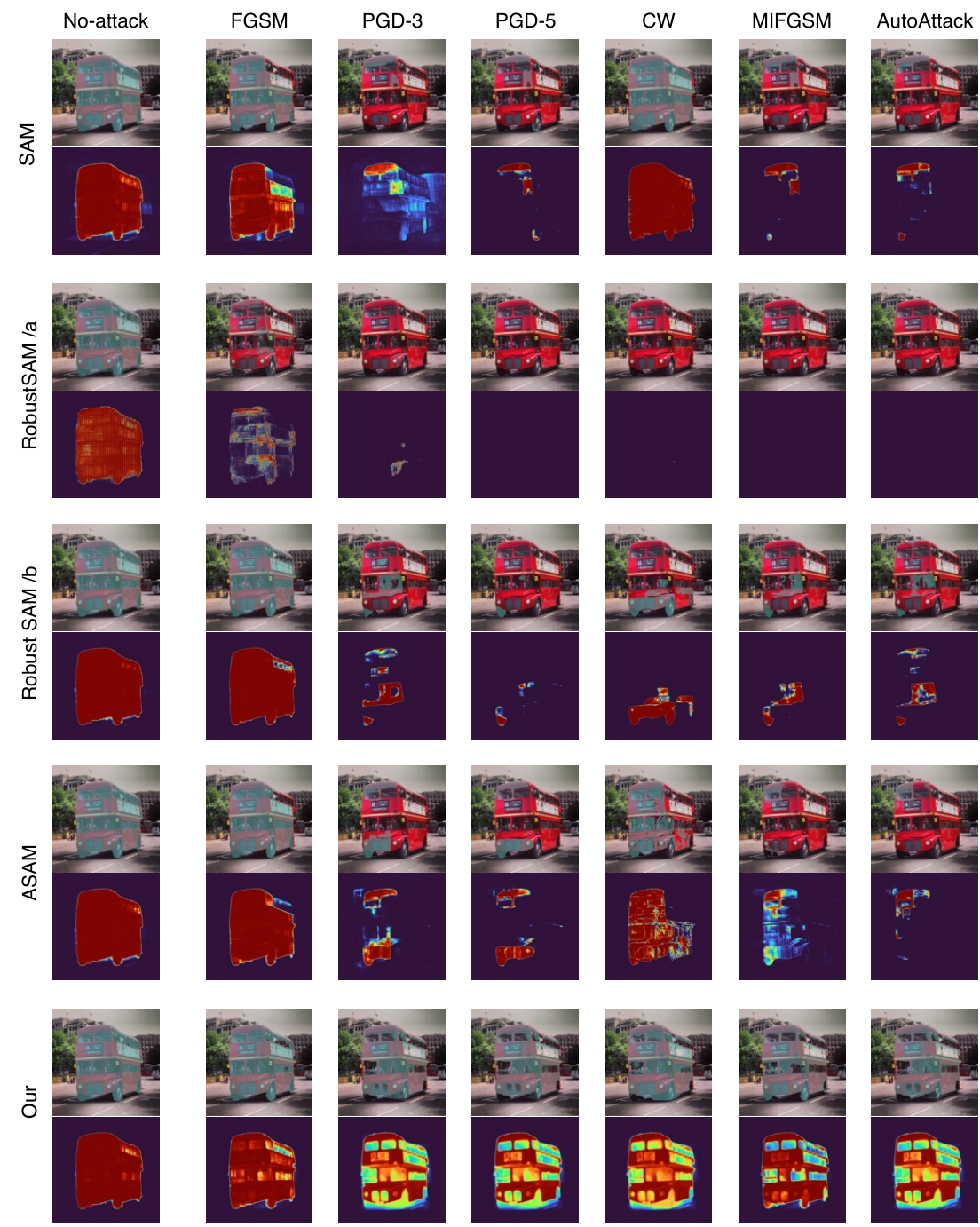}
  \caption{White-box robustness visualization with segmentation overlays and confidence maps. Robuster SAM shows stronger stability against adaptive perturbations: the predicted masks remain closer to the target object and the confidence response is less dispersed than in the attacked baselines.}
  \label{fig:wb-atk-exp3}
\end{figure}

%% file: input/exp_figure_1.tex
\begin{figure}[!t]
  \centering
  \vspace{-0.50cm}
    \includegraphics[width=1.00\linewidth]{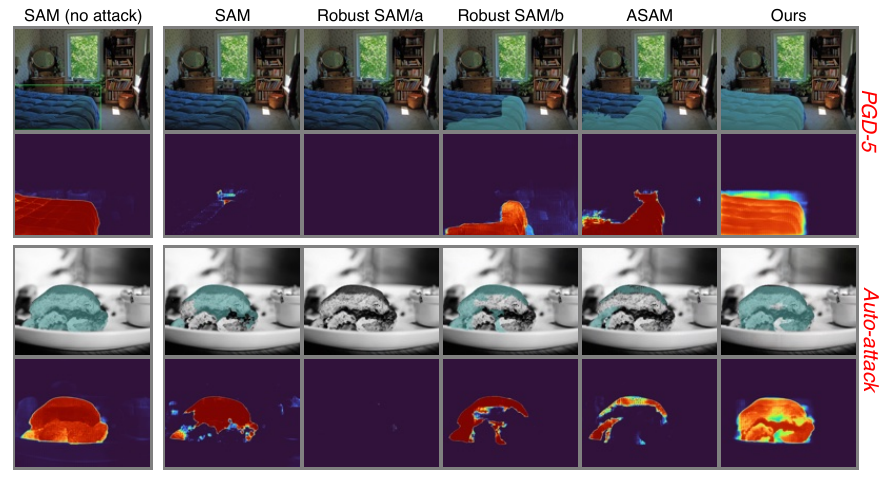}
  \caption{Qualitative comparison under white-box adversarial attacks. Robuster SAM preserves more coherent segmentation masks and confidence maps than the original SAM and robust baselines. More qualitative comparisons are provided in the appendix.}
  \label{fig:exp1}
    \vspace{-0.35cm}
\end{figure}

%% file: input/exp_figure_3.tex
\begin{figure}[bh]
  \centering
  \includegraphics[width=1.0\linewidth]{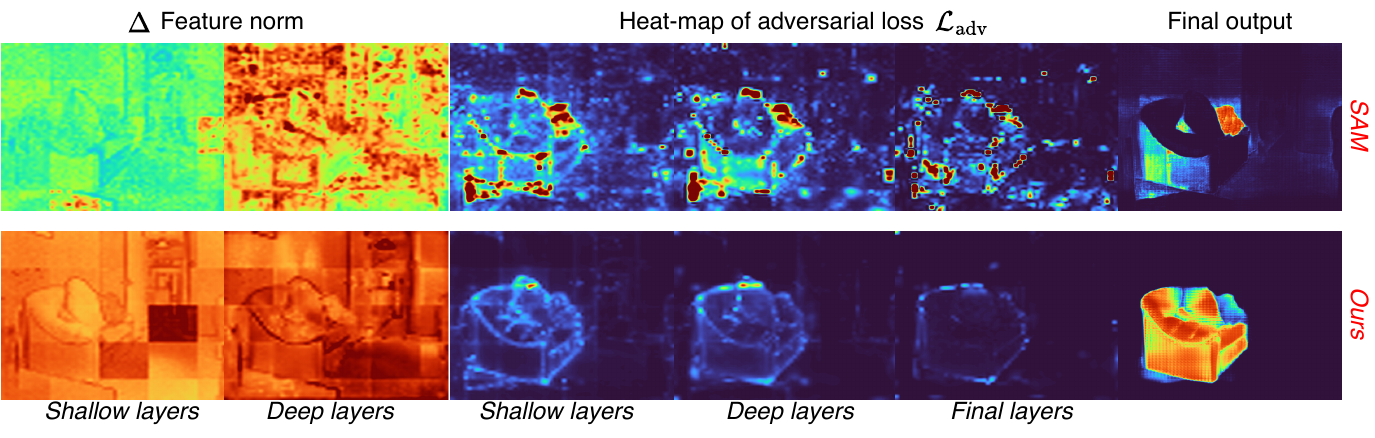}
  \caption{Analysis of feature consistency and adversarial activations. {Layer-wise feature norm variation ($\Delta$) and adversarial-loss heatmaps show feature changes and within-row spatial activation patterns in the displayed examples.}}
  \label{fig:ablations}
\end{figure}

%% file: input/appendix-black-box-fig.tex
\begin{figure}[p]
  \centering
    \includegraphics[width=0.80\linewidth]{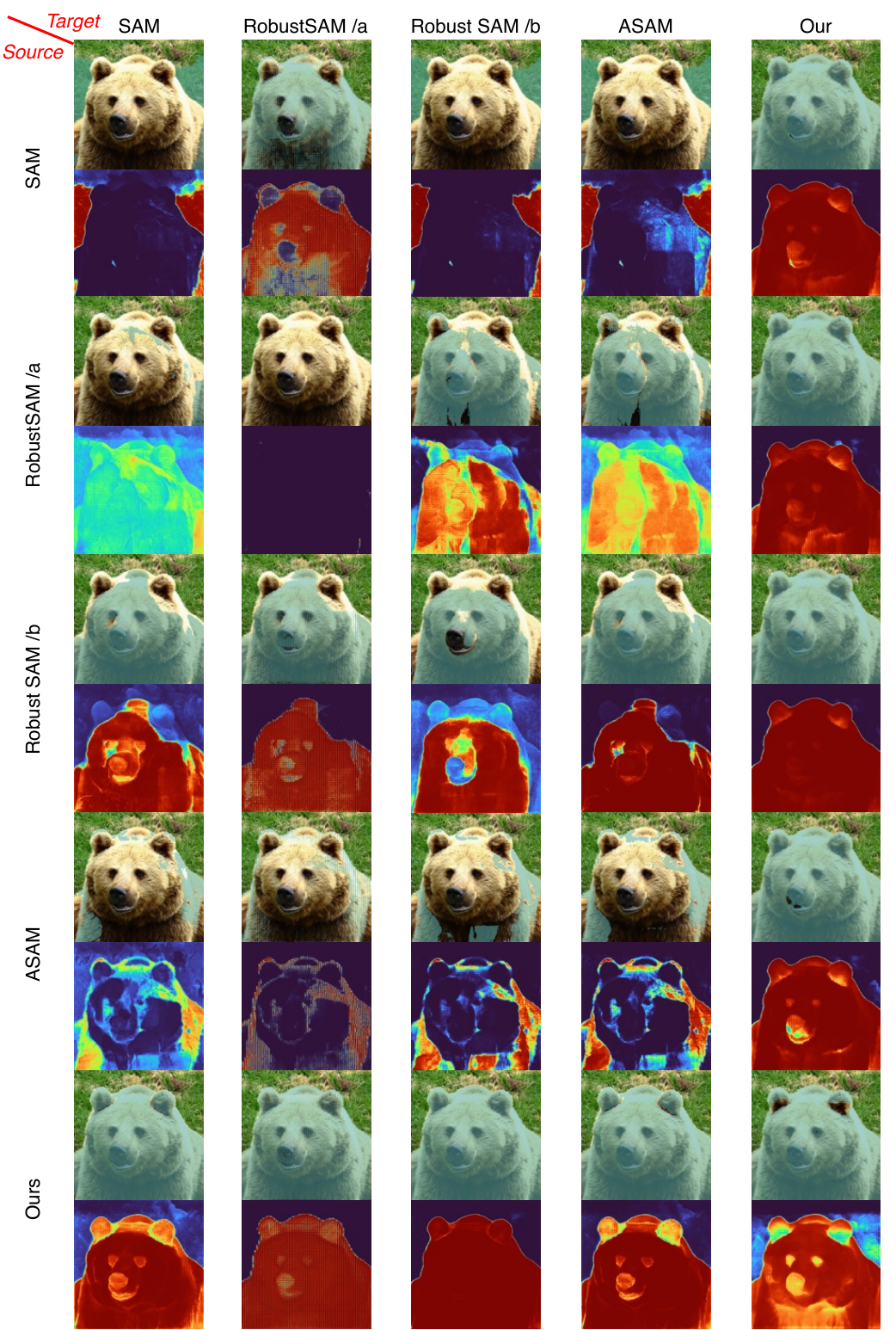}
  \caption{Qualitative black-box transfer results with PGD-5 adversarial examples. Perturbations are generated on a source model and then evaluated on different target models. Robuster SAM remains more stable under transferred perturbations, producing segmentation overlays and confidence maps that better align with the prompted object.}
  \label{fig:bb-atk-exp1}
\end{figure}